\documentclass[11pt]{article}

\usepackage[letterpaper,margin=1in]{geometry}
\usepackage[T1]{fontenc}
\usepackage[utf8]{inputenc}
\usepackage{mathptmx}
\usepackage{amsmath}
\usepackage[nopatch=footnote]{microtype}
\usepackage{setspace}
\usepackage{lineno}

\usepackage{graphicx}
\usepackage{booktabs,tabularx,array}
\usepackage{float}
\usepackage[section]{placeins}
\usepackage[font=small,labelfont=bf,labelsep=period,singlelinecheck=false]{caption}

\usepackage[authoryear,round]{natbib}
\usepackage{xurl}
\usepackage[hidelinks]{hyperref}

\usepackage{authblk}

\usepackage{fancyhdr}
\fancypagestyle{plain}{\fancyhf{}\fancyfoot[C]{\small\thepage}}

\newcommand{\figplaceholder}[2]{\fbox{\parbox[c][7cm][c]{0.9\textwidth}{\centering\Large\textbf{#1}\\[6pt]\normalsize (file: \texttt{#2})}}}
\newcommand{\paperfig}[2]{\IfFileExists{figures/#1.pdf}{\includegraphics[width=\textwidth]{figures/#1.pdf}}{\IfFileExists{figures/#1.png}{\includegraphics[width=\textwidth]{figures/#1.png}}{\figplaceholder{#2}{figures/\detokenize{#1}}}}}

\title{\bfseries Pattern Storage and Retrieval in CA3-Inspired Spiking Neural Networks at Reduced Scales}
\author[1]{Ribka Tiruneh}
\author[1]{Joseph A. Kilgore}
\author[1,*]{Gina C. Adam}
\affil[1]{Department of Electrical and Computer Engineering, The George Washington University, Washington, DC, United States}
\affil[*]{Corresponding author: Gina C. Adam, \href{mailto:ginaadam@gwu.edu}{ginaadam@gwu.edu}}
\date{}

\begin{document}

\maketitle
\thispagestyle{plain}

\begin{abstract}
\noindent Understanding which features of biological neural circuits are needed for stable memory storage and pattern completion can reveal how the brain forms and retrieves memories and can guide the design of adaptive and energy-efficient artificial neural networks. The hippocampal CA3 region is believed to support associative memory through recurrent excitation, inhibitory regulation, and synaptic plasticity. Although full-scale CA3 models have demonstrated robust cell-assembly formation and retrieval, whether these functions persist in highly reduced networks with severe size and connectivity constraints remains unclear. We investigate associative memory and pattern completion in CA3-inspired spiking neural networks with three cell types, reduced at three scales to 198 to 3,750 neurons and compare them with a full-scale model of 84,053 neurons. We propose a joint optimization of resting activity, firing rates and memory, and use it to tune the network parameters that included connection probabilities, synaptic gains, background drive, and the plasticity rule at every scale. We evaluate retrieval with a correlation-based reconstruction score that measures improvement beyond the partial cue. We also report other memory measures precision, recall, and the specificity of recall to the cued assembly. When half of an assembly was cued, the reduced networks completed patterns on held-out random seeds at least as accurately as the full-scale network and almost no cell outside the cued assembly fired. Even when only 30\% of the assembly was cued, recall stayed accurate, failing only in cases of severe pattern degradation or insufficient training. One recall in the reduced networks required 51 to 904 times fewer synaptic operations than in the full-scale network, in which most synaptic operations were due to background activity and interneuron types not included in the reduced networks. These results indicate that core CA3-like associative-memory properties can persist under strong structural and activity constraints and motivate compact, biologically grounded approaches to neuromorphic computing.

\medskip
\noindent\textbf{Keywords:} spiking neural networks, associative memory, hippocampal CA3, pattern completion, spike-timing-dependent plasticity, short-term plasticity, neuromorphic computing
\end{abstract}

\section{Introduction}

The hippocampal CA3 region has long been proposed to function as an autoassociative memory network capable of retrieving complete representations from partial or degraded inputs. One of the characteristics of CA3 circuitry that make it well suited for this task is recurrent excitatory connections. Stimulation of a subset of neurons within a pattern can activate other neurons in the representation through strengthened recurrent connections. Many theoretical models of autoassociative and attractor memory of hippocampus and CA3 use this idea \citep{marr1971,hopfield1982,treves1994,rolls2006}. Experimental evidence also suggested the role of CA3 in retrieval of incomplete information \citep{nakazawa2002}.

Hebbian learning \citep{hebb1949} offers a theoretical framework for how repeated activation of neurons can lead to increased synaptic strength between them. Spike-timing-dependent plasticity (STDP) \citep{markram1997,bi1998,song2000} adds a temporal component to Hebbian learning where the relative timing of pre- and postsynaptic activity influences synaptic strength. Recurrent circuits can use these STDP rules to form a cell assembly from repeated experience with a stimulus pattern without the need for error information.

More recent studies provide evidence for plasticity at recurrent CA3 synapses. \citet{li2024} reported behavioral timescale synaptic (BTSP) plasticity of recurrent CA3-CA3 synapses during the formation of place fields. An attractor network model with plasticity at recurrent connections simulated in that study accommodated a large number of stored memories. Although the behavioral timescale plasticity that is tied to such events as place field formation is different from the STDP rule applied in this study, the general principle still applies: plasticity at synapses between cells in the CA3 region can reshape the network in such a way as to enable it to store and recall memories. Synaptic strength can also vary on shorter timescales through synaptic facilitation and depression \citep{tsodyks1997,markram1998,tsodyks1998} influencing propagation of recurrent activity during retrieval.

Recent research has identified features of the recurrent CA3 circuit that may support pattern completion. In a study combining physiology and large scale network modeling, \citet{guzman2016} investigated recurrent connections among CA3 pyramidal cells. Electrophysiological experiments revealed low levels of recurrent connectivity and specific connectivity motifs. This suggests that even low levels of recurrent connectivity with particular connection motifs can support robust pattern completion. In contrast, research by \citet{sammons2024} using 3D electron microscopy, electrophysiological and spiking network modeling techniques to study recurrent connections in CA3 found that the probability and strength of recurrent connections and the number of activated neurons in an assembly influenced pattern completion in their models. Other factors, including overall network size, had less influence under the conditions of their study. This research implies increasing the number of neurons of a network does not always enhance associative memory and that connectivity of the neurons is important for associative memory.

Computational models offer advantages over other approaches for investigating these relationships because it is easier to separately vary network features in silico than in vitro or in vivo. CA3 models range from highly abstracted attractor models to more realistic spiking models that use biologically derived data about hippocampal neurons and synapses. The online database Hippocampome.org \citep{wheeler2024} has curated experimental data to provide simulation-ready neuronal parameters of the rodent hippocampal formation. The project classified neuron types, assembled information on their intrinsic firing properties, synaptic physiology and connectivity. The data made possible the development of biologically realistic models with many empirically based constraints.

Using that data, \citet{kopsick2023} developed a full-scale spiking mouse CA3 model with about 90,000 neurons and 250 million synapses. After transient activation, the model settled into a stable resting state oscillation that matched some features of experimental data for different types of neurons. A later model by the same authors investigating associative memory had 84,053 neurons and around 176 million synapses \citep{kopsick2024}. Synaptic plasticity in the model helped form cell assemblies that could be reactivated by partial or degraded stimuli. The models showed biologically realistic CA3 networks can perform associative memory tasks.

Like other hippocampal regions, CA3 neurons exhibit temporal organization in their neural spiking. Recent behavioral studies suggest that these temporal patterns are related to behavior. \citet{ku2024} reported that the timing of CA3 spiking relative to theta activity in distal CA1 was correlated with task performance during a recognition memory task. \citet{ahmadi2025} found that dentate gyrus and medial entorhinal cortex inputs differentially contribute to CA3 timing within the theta cycle. These studies suggest the timing of neural spiking, in addition to firing rate, may be important for memory function. These findings, however, do not establish that any specific resting-state rhythm is necessary for pattern completion. The larger-scale model of \citet{kopsick2023} had an unexpected strong beta-range oscillation at about 16~Hz that was not the typical resting-state oscillation in the hippocampus as noted by the authors. However, the latter model that had memory function \citep{kopsick2024}, did not exhibit strong resting state dynamics.

Full-scale models can confirm that multiple biological mechanisms can explain specific behaviors, but they cannot confirm which biological mechanisms, neurons, or synapses are needed for a behavior. One approach to answering these questions is to severely prune a network and test which functions remain. To this end, \citet{kilgore2026} developed a downscaling procedure that built a CA3 network with three cell types and 179 neurons that reproduced the resting-state dynamics of the model of \citet{kopsick2023}, although at much higher firing rates. However, that reduced network was not tested for associative memory.

Smaller networks have fewer neurons and synapses. Yet neuron count alone is not sufficient to estimate a network's computational cost. A small network with rapid neuron firing can produce a large number of spikes, and many more synaptic events if each spike is transmitted to many postsynaptic targets. Recent neuromorphic benchmarking work for example defines effective synaptic operation from neuronal activations and their fan-out connections \citep{yik2025}. RTL-level studies similarly show that spike count is related to power consumption and that synaptic-operation count can provide an even closer estimate of dynamic computational activity \citep{kang2025}. Synaptic transmission also accounts for much of the energy used by the brain \citep{attwell2001}, so the same count is a useful measure of activity for biological and artificial networks alike.

In this paper, we ask whether associative memory survives when a biologically constrained CA3 model is reduced at three scales. To this end, we make three contributions. First, we show that networks of 198 to 3,750 pyramidal, basket and MFA ORDEN cells, 22 to 424 times smaller than the full-scale model, store patterns and complete them from partial cues at least as accurately as the full-scale model. Second, we map how retrieval depends on pattern degradation, the amount of training, the number of stored patterns and assembly size, and we compare the resting dynamics of the reduced and full-scale networks. Third, we quantify the cost of a recall in synaptic operations. We propose a joint optimization of resting activity, firing rates and memory, which we used to obtain these networks.

\section{Materials and Methods}\label{sec:2}

\subsection{Source model and reduced network architecture}\label{sec:arch}

The reduced networks were derived from the full-scale spiking model of mouse CA3 of \citet{kopsick2024}, which contains 84,053 neurons of eight types, and we used the neuron, synapse and connectivity parameters of that model. Neuron parameters are obtained by fitting the Izhikevich model to firing patterns recorded in current injection experiments in \citet{komendantov2019} and \citet{venkadesh2018,venkadesh2019}. Synaptic parameters are cell type-specific estimates of synaptic strength and short-term plasticity obtained by fitting the Tsodyks-Pawelzik-Markram model to published recordings, normalized across experimental conditions \citep{moradi2020,moradi2022}.

Kopsick et al. used a different set of parameters for their memory model of 2024 \citep{kopsick2024} than their resting state model of 2023 \citep{kopsick2023}. Our preliminary tests showed the parameter set from 2023 succeeded in storing patterns but failed to complete them when presented only with partial cues. This study used the 2024 parameters (Supplementary Table~S1).

\begin{figure}[!htbp]
\begin{center}
\paperfig{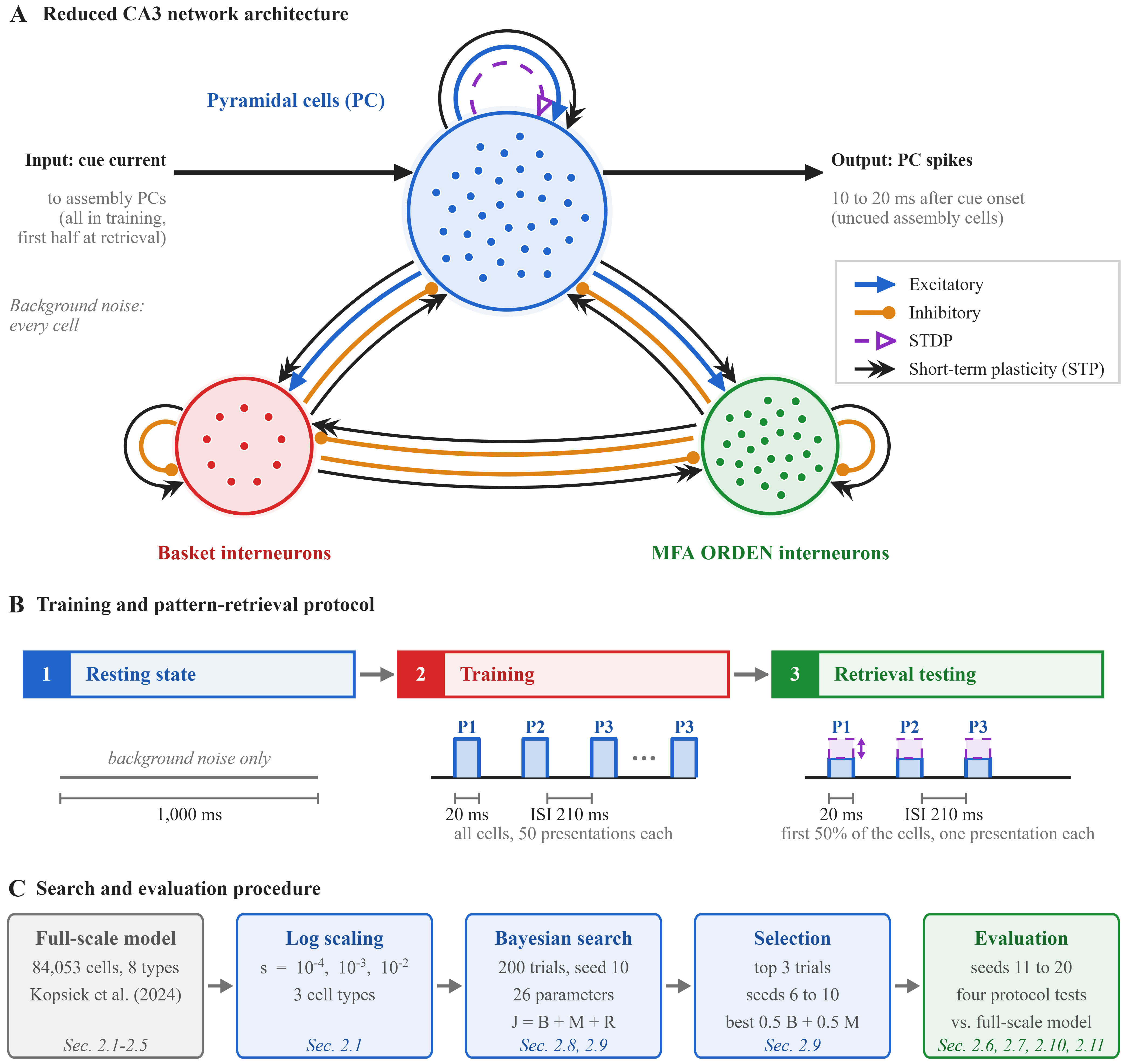}{Figure 1}
\end{center}
\caption{Reduced network, protocol and procedure. \textbf{(A)} Reduced CA3 network architecture: pyramidal cells (PC), basket interneurons and MFA ORDEN interneurons, with excitatory (blue) and inhibitory (orange) connections. Spike-timing-dependent plasticity (STDP) acts on the recurrent PC-to-PC synapses, and short-term plasticity (STP) on all pathways. The external input, a current pulse, is injected into the pyramidal cells of an assembly; the output is the spiking of the pyramidal cells 10 to 20~ms after cue onset. Background noise reaches every cell. \textbf{(B)} Training and pattern-retrieval protocol: (1) resting state with background noise only; (2) training, in which every cell of each pattern (P1 to P3) is stimulated in 20~ms windows separated by 210~ms, 50 presentations per pattern; (3) retrieval testing, in which the first 50\% of the cells of each trained pattern are stimulated with the same timing, one presentation per pattern; the double-headed arrow marks the uncued share of the pattern, the pattern degradation, which was varied in the protocol tests (Section~\ref{sec:eval}). The recorded activity in each phase is shown in Figures~\ref{fig:storage}A--C. \textbf{(C)} Search and evaluation procedure: the full-scale model is scaled to three sizes, each network is optimized over 26 parameters in 200 trials, the three best trials are compared on seeds 6 to 10, and the selected network is evaluated on seeds 11 to 20 and in four protocol tests.}\label{fig:methods}
\end{figure}

We retained three of the eight neuron types in the reduced model: pyramidal cells (75,377 in the full-scale model) and two types of interneuron, basket cells (115 total) and MFA ORDEN interneurons (562). All nine possible connections among neuron types, namely, recurrent excitation among pyramidal cells and excitation of both interneuron types, as well as inhibition of all three neuron types by both types of interneuron are represented in this model (Figure~\ref{fig:methods}A).

The network was first reduced with the log scaling procedure \citep{kilgore2026,arroyo2024}. For a scale factor $s$, each population was scaled as

\begin{equation}
N = N_0 \, s^{2/3}
\label{eq:1}
\end{equation}

and the number of synapses in each pathway as

\begin{equation}
S = S_0 \, s , \qquad S_0 = p_0 \, N_0^{\mathrm{pre}} N_0^{\mathrm{post}}
\label{eq:2}
\end{equation}

where $p_0$ is the full-scale connection probability. The reduced connection probability follows as $p = S/(N_{\mathrm{pre}} N_{\mathrm{post}})$. Population sizes were truncated to integers with a minimum of one cell, and connection probabilities were limited to 1. The procedure was applied at three scale factors, $s = 10^{-4}$, $10^{-3}$ and $10^{-2}$ (Table~\ref{tab:scales}).

\begin{table}[!htbp]
\caption{Network scales. Cell counts are those given by the scaling rule, before optimization. The synapse limit is the largest expected number of synapses a candidate network may have (Section~\ref{sec:opt}). Assembly sizes are explained in Section~\ref{sec:protocol}.}\label{tab:scales}
\centering
\fontsize{9}{11}\selectfont
\begin{tabular}{l r r r r}
\toprule
\textbf{Quantity} & \textbf{\textit{s} = 10\textsuperscript{\textminus{}4}} & \textbf{\textit{s} = 10\textsuperscript{\textminus{}3}} & \textbf{\textit{s} = 10\textsuperscript{\textminus{}2}} & \textbf{Full scale} \\
\midrule
Pyramidal cells & 162 & 753 & 3,498 & 75,377 \\
Basket cells after scaling & 1 & 1 & 5 & 115 \\
MFA ORDEN cells after scaling & 1 & 5 & 26 & 562 \\
Expected synapses after scaling & 14,402 & 143,983 & 1,439,807 & $1.44 \times 10^{8}$ \\
Synapse limit in the search & 20,000 & 200,000 & 2,000,000 & none \\
Assembly size (cells) & 20 & 38 & 74 & 275 \\
Cued cells in the baseline test & 10 & 19 & 37 & 138 \\
Assembly as share of pyramidal cells & 12.3\% & 5.0\% & 2.1\% & 0.36\% \\
Largest number of non-overlapping assemblies & 8 & 19 & 47 & 274 \\
\bottomrule
\end{tabular}
\end{table}

Because a single interneuron does not effectively reproduce population-level inhibition, two free parameters were used to determine the number of interneurons (Section~\ref{sec:opt}), while the size of pyramidal population is fixed at its scaled value. Connections between populations of neurons were created randomly with a probability for each type of connection obtained using a procedure described in Section~\ref{sec:opt} and a 1-ms delay. We used the full scale initial weight values unchanged: 0.625 for pyramidal to pyramidal synapse, 0.75 for all other connections involving pyramidal synapse, and 1.0 for interneuron-to-interneuron connections.

Supplementary Table~S2 lists the connection probabilities and synaptic gains of the selected network at $s = 10^{-4}$, and Supplementary Tables~S3 and S4 list those at $s = 10^{-3}$ and $s = 10^{-2}$.

\subsection{Neuron model}\label{sec:neuron}

Neurons were simulated with the nine-parameter Izhikevich model \citep{izhikevich2007}. The membrane potential $v$ and the recovery variable $u$ evolve as

\begin{equation}
C \frac{dv}{dt} = k (v - v_r)(v - v_t) - u + I, \qquad \frac{du}{dt} = a \left[ b (v - v_r) - u \right]
\label{eq:3}
\end{equation}

with the reset

\begin{equation}
\text{if } v \ge v_{\mathrm{peak}}: \quad v \leftarrow c, \quad u \leftarrow u + d
\label{eq:4}
\end{equation}

Here, $C$ is membrane capacitance, $v_r$ is resting potential, $v_t$ is the instantaneous threshold, and $k$ is a steepness parameter of voltage dependence. Parameters $a$ and $b$ set the time scale and voltage sensitivity of the recovery variable $u$. Parameters $c$ and $d$ are post-spike reset values for $v$ and $u$. $I$ is the aggregate of all synaptic, background, and applied stimulus currents. The parameter sets (Supplementary Table~S1) were held fixed in all simulations. Equations were integrated numerically with a fourth-order Runge-Kutta algorithm and five substeps per 1~ms integration time step.

\subsection{Synaptic transmission and short-term plasticity}\label{sec:stp}

Synapses were conductance based. Short-term plasticity was incorporated separately for each input connection using the Tsodyks-Markram formalism \citep{tsodyks1997}. Two variables characterize the state of each synapse: utilization $u$ and fraction of available resources $x$.

\begin{equation}
\frac{du}{dt} = -\frac{u}{\tau_u} + U (1 - u) \sum_k \delta(t - t_k), \qquad \frac{dx}{dt} = \frac{1 - x}{\tau_x} - u \, x \sum_k \delta(t - t_k)
\label{eq:5}
\end{equation}

where $U$ is baseline utilization, $\tau_u$ is the facilitation time constant, $\tau_x$ is the recovery time constant, and $t_k$ the presynaptic spike times. A presynaptic spike produces a postsynaptic conductance increment proportional to the synaptic weight and fast synaptic gain of the pathway and to the product $ux$. The conductance then decays exponentially with the receptor time constant of the pathway (AMPA for excitatory pathways and GABA-A for inhibitory pathways). Slow NMDA and GABA-B conductances were held constant at zero.

The short-term plasticity parameters (Supplementary Table~S5) were taken directly from \citet{kopsick2024} and were not optimized as they describe the biological characteristic of each neuron type. Short-term plasticity occurred during all simulated phases and only altered the effective strength of transmission, not the stored weights.

\subsection{Background drive}\label{sec:bg}

Resting-state neural activity was driven by independent noise. Independently drawn background current inputs were applied to individual neurons at each 1~ms time step.

\begin{equation}
I_{\mathrm{bg}} = \min\left( L \cdot R, \; 10{,}000 \ \mathrm{pA} \right), \qquad L \sim \mathrm{Lognormal}(\mu, \sigma), \quad R \sim \mathrm{Uniform}(0, 1)
\label{eq:6}
\end{equation}

The shape parameter $\sigma$ was specified at reference values of 1.5 for pyramidal cells, 1.0 for basket cells, and 1.25 for MFA ORDEN cells. Similar to the reference, the $\sigma$ value for pyramidal cells was reduced to 1.0 for 20~ms window during pattern presentation. The location parameter $\mu$ for each population was optimized (Section~\ref{sec:opt}).

\subsection{Long-term plasticity}\label{sec:ltp}

We restricted long-term plasticity to recurrent connections between pyramidal cells and enabled it only during training. We used a symmetric potentiating STDP rule with weight changes defined as

\begin{equation}
\Delta w = \alpha_{\mathrm{STDP}} \, \exp\left( -\frac{|\Delta t|}{\tau_{\mathrm{STDP}}} \right)
\label{eq:7}
\end{equation}

for a pre- and postsynaptic spike pair with time difference $\Delta t = t_{\mathrm{post}} - t_{\mathrm{pre}}$ for either order of spikes. $\alpha_{\mathrm{STDP}}$ controls the magnitude of weight change; $\tau_{\mathrm{STDP}}$ controls the shape of the timing window. Spike pairs were formed using nearest neighbor pairing. The simulator applied aggregate weight changes once per second of simulated time. Weights were initialized to 0.625 and were allowed to grow to 21.82, the ceiling used in the reference model.

Unlike the neuron and synapse parameters, $\alpha_{\mathrm{STDP}}$ and $\tau_{\mathrm{STDP}}$ were optimized (Section~\ref{sec:opt}; selected values in Table~\ref{tab:selected}). At the end of training, weights were fixed and stored, and plasticity was disabled during testing.

\begin{table}[!htbp]
\caption{Selected network at each scale.}\label{tab:selected}
\centering
\fontsize{9}{11}\selectfont
\begin{tabularx}{\textwidth}{>{\raggedright\arraybackslash}X *{3}{>{\centering\arraybackslash}p{3.3cm}}}
\toprule
\textbf{Quantity} & \textbf{\textit{s} = 10\textsuperscript{\textminus{}4}} & \textbf{\textit{s} = 10\textsuperscript{\textminus{}3}} & \textbf{\textit{s} = 10\textsuperscript{\textminus{}2}} \\
\midrule
Trials simulated, of 200 & 128 & 152 & 145 \\
Trials over the synapse limit & 72 & 37 & 47 \\
Trials pruned, failed or unfinished & 0 & 9 pruned, 1 failed, 1 unfinished & 6 pruned, 1 failed, 1 unfinished \\
Candidates, top 3 by $J$ (trial numbers) & 124, 153, 196 & 128, 174, 173 & 182, 186, 184 \\
$J$ in the search (seed 10), per candidate & 1.018, 1.003, 0.998 & 1.005, 1.003, 1.000 & 0.987, 0.980, 0.980 \\
Mean of $0.5\,B + 0.5\,M$ on seeds 6 to 10, per candidate & 0.725, 0.741, 0.739 & 0.704, 0.759, 0.737 & 0.754, 0.748, 0.749 \\
Mean $B$ on seeds 6 to 10, per candidate & 0.509, 0.482, 0.478 & 0.526, 0.546, 0.535 & 0.518, 0.508, 0.511 \\
Mean strict $M$ on seeds 6 to 10, per candidate & 0.941, 1.000, 1.000 & 0.881, 0.972, 0.938 & 0.989, 0.988, 0.988 \\
Selected trial & 153 & 174 & 182 \\
Pyramidal, basket, MFA ORDEN cells & 162, 10, 26 & 753, 7, 144 & 3,498, 20, 232 \\
Expected synapses & 18,443 & 184,130 & 1,852,950 \\
Noise $\mu$: pyramidal, basket, MFA ORDEN & 3.69, 5.37, 4.61 & 3.65, 5.22, 4.25 & 3.65, 5.57, 5.20 \\
Start-up pulse amplitude (pA) & 26,625 & 9,501 & 6,479 \\
Start-up pulse cells (10\% of pyramidal cells) & 16 & 75 & 349 \\
$\alpha_{\mathrm{STDP}}$ & 0.0316 & 0.0578 & 0.0557 \\
$\tau_{\mathrm{STDP}}$ (ms) & 18.5 & 1.99 & 13.7 \\
\bottomrule
\end{tabularx}
\end{table}

\subsection{Training and testing protocol}\label{sec:protocol}

Each candidate model was tested in four conditions: rest, training, full-cue test and partial-cue test (Figure~\ref{fig:methods}B).

During the rest phase a newly generated network was simulated under background drive only for 5~s. The background simulation was used to compute firing rates and resting-state score (Section~\ref{sec:rest}). Then during training phase patterns were presented to non-overlapping sets of pyramidal cells. The number of pyramidal cells in a memory set, $A$, at a given scale $s$ was $A = 20\,(s/10^{-4})^{0.285}$, rounded to the nearest even number. The exponent, $\log(275/20)/\log(10^{4})$, makes the rule pass through the 20-cell assemblies used at $s = 10^{-4}$ and the 275-cell assemblies used in the full scale model at $s = 1$. It gives 38 cells at $s = 10^{-3}$ and 74 cells at $s = 10^{-2}$ (Table~\ref{tab:scales}). Three distinct patterns were stored in a network unless we otherwise specify.

Assemblies were consecutive blocks of pyramidal cell indices. Because connections were formed randomly, the index itself carried no information, and connecting to cells at particular indices was equivalent to random connection.

After delivery of a start pulse and a 1,000~ms stabilization period, patterns were repeated and presented in the same sequence. A single delivery of a pattern consisted of four 1~ms pulses at 10,000~pA to each cell in the assembly every 5~ms, totaling 20~ms of pattern delivery. There was a 210~ms interval between patterns, giving one presentation every 230~ms. Each pattern was presented 50 times with STDP enabled for a total of 34.5~s for three patterns.

Then the trained network was reloaded with plasticity off. Test cues were presented once using the same pulse and delay parameters as those used during training. A subset of cells in the assembly, half ($A/2$ cells: 10, 19, and 37 cells for the three assembly sizes), unless stated otherwise was stimulated using the same pulse protocol. Background stimulation was provided for all other neurons in all phases. The cued neurons were the lowest-numbered cells in each assembly.

\subsection{Memory measures}\label{sec:memory}

Retrieval was quantified using a reconstruction measure developed by \citet{kopsick2024} based on \citet{guzman2021}. Stimulus responses were indicated as binary vectors for all pyramidal cells of the network, with a 1 assigned to each pyramidal cell that spiked at any point during the last 10 milliseconds of a 20-millisecond stimulus period.

For each pattern, we computed two Pearson correlations between binary vectors. Input correlation $r_{\mathrm{in}}$ is the correlation between full and partial cues. Output correlation $r_{\mathrm{out}}$ is the correlation between neural responses to the last training presentation of the full pattern and partial cues. Reconstruction is the normalized gain of the output over input correlations.

\begin{equation}
\mathrm{Reconstruction} = \frac{r_{\mathrm{out}} - r_{\mathrm{in}}}{1 - r_{\mathrm{in}}}
\label{eq:8}
\end{equation}

Because this metric takes the trained response as reference, a network whose assemblies spread to other cells during training could still score well. We therefore also measured reconstruction based on the stored assembly pattern, with 1s in locations corresponding to assembly member neurons and 0s elsewhere, reporting the lower of the two reconstructions as strict reconstruction. Pattern-average strict reconstruction was used as the memory component in optimization and selection procedures (Section~\ref{sec:opt}).

We also report precision, recall, and F1 for cells in the assembly that were not cued, as well as the number of non-assembly cells that fired. Here, true positives are unstimulated assembly pyramidal cells that fired, false negatives are unstimulated assembly pyramidal cells that did not fire, and false positives are firing non-assembly pyramidal cells.

Correlation is undefined when no cells, or every cell, are active. Solutions in which these cells are selected received a slightly lower score in the optimization process than any valid score.

\subsection{Resting state score}\label{sec:rest}

Resting activity was measured with the four-term fitness function of \citet{kilgore2026}, based on the 5~s rest run, and used here as published.

\begin{equation}
B = 0.4 \, S + 0.4 \, P + 0.1 \, F + 0.1 \, C
\label{eq:9}
\end{equation}

Each term lies between 0 and 1.

\textit{Sustained activity ($S$).} The last second of the trial was divided into 15 windows of 66~ms each. $S$ is the square of the fraction of bin and population pairs that contain at least one spike.

\textit{Periodicity ($P$).} The power spectrum of the average membrane potential of the first 128 pyramidal cells output by the simulator for each population was smoothed across 10 adjacent frequency bins and fit to a straight line in a log-log coordinates. Theta (4--12~Hz), beta (13--25~Hz), and gamma (25--100~Hz) band score rises linearly between 0 and 1 as the maximum ratio of power to the fit line goes from 1 to 11. Overall $P$ score is 0.3 times the theta band score plus 0.5 times the beta band score plus 0.2 times the gamma band score.

\textit{Firing rates ($F$).} The mean firing rate $r$ for each population during rest was compared to the target rate $r^{*}$.

\begin{equation}
F = \frac{1}{3} \sum_{i} \exp\left( -\frac{(r_i - r_i^{*})^2}{2 \, (0.1 \, r_i^{*})^2} \right)
\label{eq:10}
\end{equation}

The targets were the resting rates of the full-scale model \citep[][Table~3]{kopsick2024}: 0.42~Hz for pyramidal cells, 8.2~Hz for basket cells and 1.04~Hz for MFA ORDEN cells. We computed the rates over the whole 5~s rest run, as the mean of the rates in ten consecutive 500~ms blocks.

\textit{Structural variation ($C$).} The same Gaussian function as in Equation~(\ref{eq:10}), with the value after scaling as the target and a width of 10\% of that value, was applied to each connection probability and the average of the nine pathways was taken.

However, the original Gaussian penalty $F$ does not offer enough guidance to the optimizer. A network with firing rates that are off by 30\% of the target scores 0.01, and networks with firing rates that differ by a factor of 2 score essentially zero. All such networks look alike to the search as a result. In an early round of optimization without the second rate penalty term, the highest-scoring network recalled well, but its basket and MFA ORDEN cells fired at 17 and 11~Hz, respectively, compared to target rates of 8.2 and 1.04~Hz. To improve performance, we added a second, more slowly varying rate penalty term to the optimization.

\begin{equation}
R = \frac{1}{3} \sum_{i} \frac{1}{1 + \left[ \log_2 ( r_i / r_i^{*} ) \right]^2}
\label{eq:11}
\end{equation}

$R$ equals 1 on target and 0.5 when a rate is off by a factor of two. $R$ was used only to guide the search. Reported resting-state scores are $B$ as defined above, without $R$.

\subsection{Optimization}\label{sec:opt}

We propose a joint optimization that searches network and plasticity parameters together and scores resting activity, firing rates and memory at once (Figure~\ref{fig:methods}C). We simulated each candidate through all phases with a single random seed and scored it by

\begin{equation}
J = 0.5 \, B + 0.5 \, M + 0.25 \, R
\label{eq:12}
\end{equation}

where $B$ represents a resting state score, $M$ represents the average of strict reconstructions over all patterns, and $R$ the smooth rate term (Sections~\ref{sec:memory} and~\ref{sec:rest}). Candidates with more synapses than the allowed limit (Table~\ref{tab:scales}) were not simulated. They received an objective function score of $-10$ minus their relative extra synapses, so they would always rank below simulated candidates.

The search included 26 parameters (Table~\ref{tab:search}) and was performed with Optuna's Tree-structured Parzen Estimator model using default settings and a sampler seed value of 42. We used a seed of 10 to simulate each candidate. All different scales used the same parameters, search ranges, objective function and seed values. Only synapse limit and the assembly size changed with the scale. Two pathways were constrained to maintain connectivity between MFA ORDEN and pyramidal cells. For pyramidal to MFA ORDEN and MFA ORDEN to pyramidal synapses, the gain multiplier could not fall below 1, the reference gain, and the connection probability could not fall below its value after scaling (0.549 and 0.166).

\begin{table}[!htbp]
\caption{Optimized parameters and search ranges. $p_s$ is the connection probability after scaling.}\label{tab:search}
\centering
\fontsize{9}{11}\selectfont
\begin{tabularx}{\textwidth}{l c X}
\toprule
\textbf{Parameter} & \textbf{Number} & \textbf{Range} \\
\midrule
Basket population multiplier & 1 & 0.9 to 10 \\
MFA ORDEN population multiplier & 1 & 0.9 to 30 \\
Fast synaptic gain multiplier, per pathway & 9 & 0 to 5; 1 to 5 for pyramidal to MFA ORDEN and MFA ORDEN to pyramidal \\
Connection probability, excitatory pathways & 3 & $0.5\,p_s$ to $\min(1, 2p_s)$; $p_s$ to 1 for pyramidal to MFA ORDEN \\
Connection probability, inhibitory pathways & 6 & 0.5 $p_s$ to 1; $p_s$ to 1 for MFA ORDEN to pyramidal \\
Noise location $\mu$, pyramidal & 1 & 3.0 to 5.5 \\
Noise location $\mu$, basket & 1 & 4.5 to 6.0 \\
Noise location $\mu$, MFA ORDEN & 1 & 3.0 to 5.5 \\
Start-up pulse amplitude (pA) & 1 & 5,000 to 30,000 \\
$\alpha_{\mathrm{STDP}}$ & 1 & 0.005 to 0.06 \\
$\tau_{\mathrm{STDP}}$ (ms) & 1 & 1 to 20 \\
\bottomrule
\end{tabularx}
\end{table}

These constraints were applied after a preceding 400-trial search selected a network with MFA ORDEN cells almost disconnected from the pyramidal cells.

For the reported results, the $s = 10^{-4}$ search started from the three highest scoring earlier parameter sets from searches described in the preceding paragraph queued as its first trials. At $s = 10^{-3}$ and $s = 10^{-2}$ three highest scoring parameter sets of the new $s = 10^{-4}$ search were transferred to the new scale. Each connection probability was multiplied by the ratio of its scaled values at the two scales and kept within the search range. We kept gains, noise parameters, start-up amplitude and STDP parameters at their $s = 10^{-4}$ values. We set interneuron counts in proportion to the pyramidal population, with the number of MFA ORDEN cells reduced where needed to stay within the synapse limit.

All searches were run for 200 trials. The top three trials based on $J$ were rerun through all three phases with seeds 6 to 10. We calculated the average of results for $0.5\,B + 0.5\,M$ across seeds. The smooth rate $R$ was not part of the criterion. Only trials with defined memory results for all five seeds were eligible. We selected the eligible trial with the highest average (Table~\ref{tab:selected}).

\subsection{Evaluation and robustness tests}\label{sec:eval}

No reported result uses a seed that was used to choose a network. The search used seed 10 and seeds 6--10 to select the network. At each scale, the selected network was re-simulated through all three phases with seeds 11 to 20 under the baseline protocol. We report results as mean and standard deviation across these ten seeds. For baseline runs we also saved the network before training and after 20, 40 and 50 presentations to follow the recurrent weights during learning.

Four additional tests varied one element of the protocol and used seeds 11--15 and were run at every scale, with the values set relative to assembly size $A$ at each scale (Table~\ref{tab:tests}).

\begin{table}[!htbp]
\caption{Robustness tests. Each test changed one element of the baseline protocol at every scale; the elements in the last column were held at their baseline values. $A$ is the assembly size of each scale (Table~\ref{tab:scales}). Seeds 11 to 15.}\label{tab:tests}
\centering
\fontsize{9}{11}\selectfont
\begin{tabularx}{\textwidth}{>{\raggedright\arraybackslash}p{4.3cm} >{\raggedright\arraybackslash}X >{\raggedright\arraybackslash}X >{\raggedright\arraybackslash}X >{\raggedright\arraybackslash}p{2.7cm}}
\toprule
\textbf{Test} & \textbf{Values at \textit{s} = 10\textsuperscript{\textminus{}4}} & \textbf{Values at \textit{s} = 10\textsuperscript{\textminus{}3}} & \textbf{Values at \textit{s} = 10\textsuperscript{\textminus{}2}} & \textbf{Held at baseline} \\
\midrule
Pattern degradation, 50 to 95\% of $A$ (cells cued; 10, 8, 6, 4, 3, 2 and 1 twentieths of $A$, rounded) & 10, 8, 6, 4, 3, 2, 1 & 19, 15, 11, 8, 6, 4, 2 & 37, 30, 22, 15, 11, 7, 4 & 3 patterns, 50 presentations \\
Number of patterns & 3, 4, 5, 6, 7 & 3, 4, 5, 6, 7 & 3, 4, 5, 6, 7 & $A/2$ cued, 50 presentations \\
Amount of training (presentations) & 1, 5, 10, 20, 35, 50, 65 & the same & the same & 3 patterns, $A/2$ cued \\
Assembly size (cells, half cued) & 10, 20, 30 & 19, 38, 57 & 37, 74, 111 & 3 patterns, 50 presentations \\
\bottomrule
\end{tabularx}
\end{table}

We calculated synaptic operations (SynOps) for each population of neurons, each spike of a population is counted as many operations as that population has expected outgoing connections. For partial-cue presentation, the window is split into three. Background is the count expected from the activity in 30~ms before the cue. Stimulus is the count from the spikes of the cued pyramidal cells during the cue (0 to 21~ms, the 20~ms cue plus the spike that follows its last pulse), which the stimulation forces. The recall activity component represents the remainder. The total, minus the background and the stimulus, is the activity the cue evoked in the rest of the network. This is a structural estimate of activity and not a measurement of energy.

Because connections, background noise and stimulation order within assemblies are redrawn, each seed represents a different network. Tables give the means and standard deviations across seeds, averaged over the patterns of a run. Figures show the individual cue presentations and their mean (a point with three patterns rests on 30 presentations for the baseline (ten seeds) and 15 for the tests (five seeds)).

\subsection{Full-scale reference measurements}\label{sec:large}

To allow a fair comparison, we ran the full-scale network by \citet{kopsick2024} using the authors' implementation and compared our results. We computed the resting state terms $S$ and $P$ the same way as we did for the reduced network after running the model for 5~s with only background drive. The memory and cost measures come from the training and test runs.

\subsection{Simulation details and limitations}\label{sec:sim}

All simulation runs used Hippocampome branch of CARLsim 6 GPU implementation. Spike data were exchanged with millisecond resolution, and neuron dynamics were modeled with a fourth-order Runge-Kutta method and five steps per millisecond. The search used version 4.7.0 of the Optuna package. Spike data analysis was done with Python 3.13.11, NumPy 2.4.0, and SciPy 1.16.3. Figures were prepared with MATLAB. Simulations of networks with $s = 10^{-4}$ were run on an NVIDIA GeForce GTX 1050 Ti, and simulations of networks with $s = 10^{-3}$ were run on an NVIDIA Tesla T4. The network at $s = 10^{-2}$ and full-scale network were simulated on an NVIDIA L40S with the same CARLsim build (version 6.0.0, commit c4955998).

\section{Results}\label{sec:3}

\subsection{The reduced networks store patterns and complete them from half a cue}\label{sec:3.1}

\begin{figure}[!htbp]
\begin{center}
\scalebox{0.97}{\paperfig{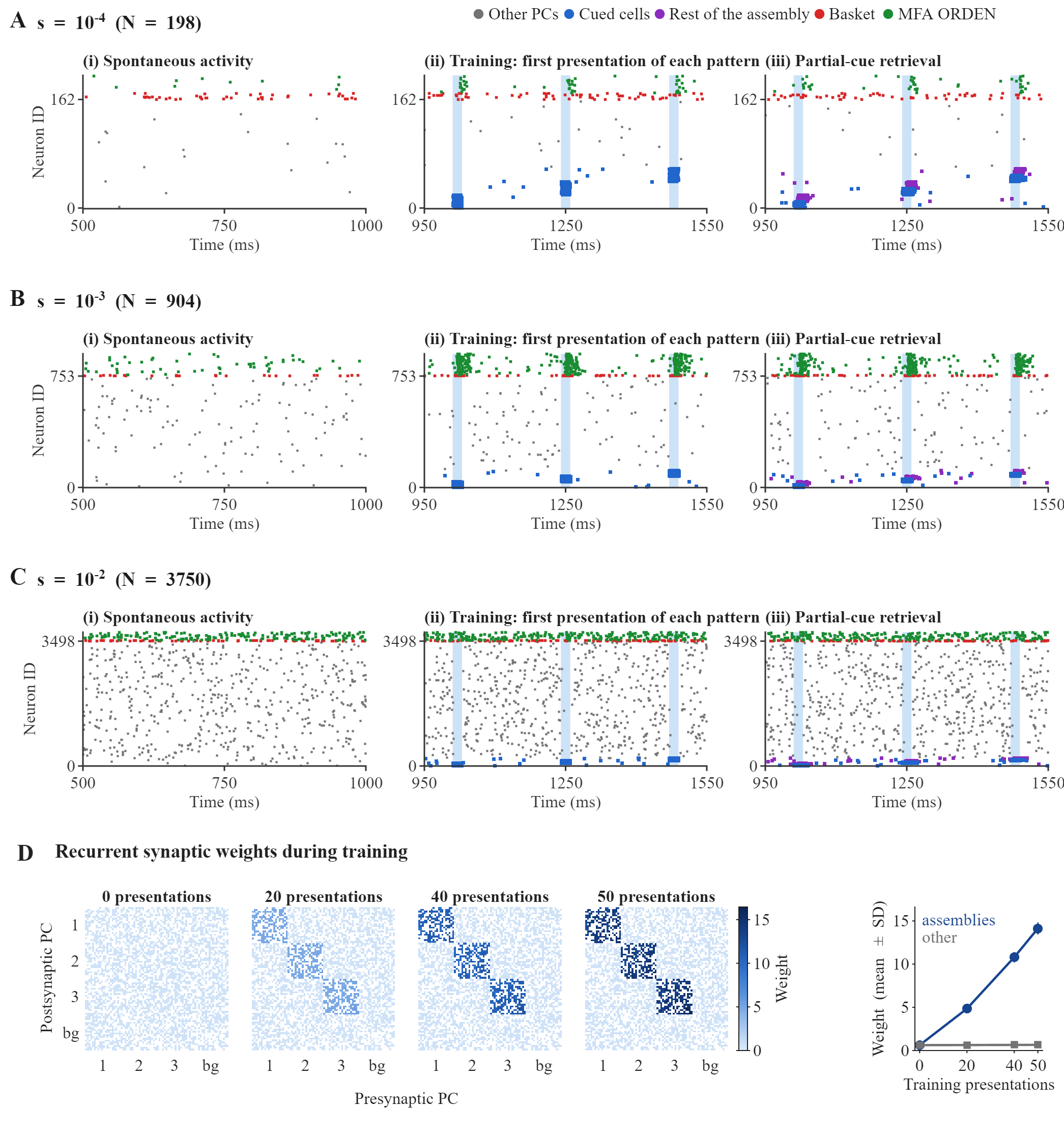}{Figure 2}}
\end{center}
\caption{Storage at each network size. \textbf{(A--C)} Activity of the baseline network at $s = 10^{-4}$ (\textbf{A}, trial 153), $10^{-3}$ (\textbf{B}, trial 174) and $10^{-2}$ (\textbf{C}, trial 182), seed 11, in the three phases: (i) spontaneous activity in the rest run, (ii) the first presentation of each pattern in training, (iii) the partial-cue test (half of the cells of each assembly cued). Neuron ID against time; blue, cued cells; purple, the rest of each assembly; gray, other pyramidal cells; red, basket cells; green, MFA ORDEN cells; shading, the 20~ms cues. \textbf{(D)} Recurrent PC-to-PC weights at $s = 10^{-4}$ after 0, 20, 40 and 50 presentations, for the cells of the three assemblies (1 to 3) and an equal number of evenly spaced pyramidal cells outside them (bg); white marks absent synapses, and all maps share one color scale. Right: mean weight ($\pm$ SD across synapses) within the assemblies and for all other PC-to-PC synapses (seed 11); after 50 presentations 14.1 and 0.66. The weights at $s = 10^{-3}$ and $10^{-2}$ are in Supplementary Figures~S1 and~S2.}\label{fig:storage}
\end{figure}

\begin{figure}[!htbp]
\begin{center}
\scalebox{0.92}{\paperfig{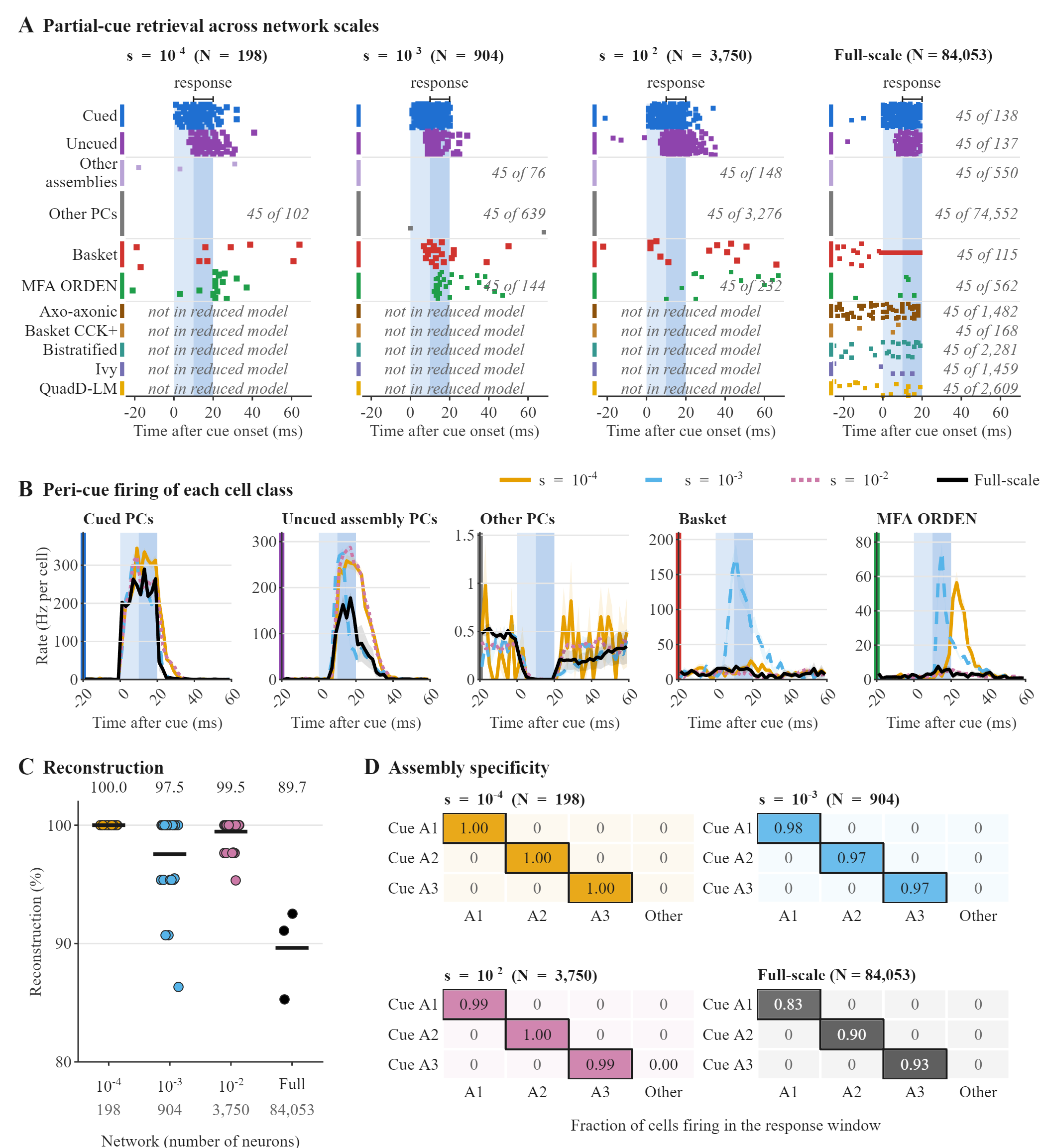}{Figure 3}}
\end{center}
\caption{Retrieval across network sizes. Columns: $s = 10^{-4}$ ($N = 198$), $10^{-3}$ ($N = 904$), $10^{-2}$ ($N = 3{,}750$) and the full-scale model ($N = 84{,}053$); orange, blue, pink and black in every panel. \textbf{(A)} Spike raster around one partial cue: cued and uncued cells of the cued assembly, cells of the other assemblies, other pyramidal cells, basket and MFA ORDEN cells, and, in the full-scale model, the five other interneuron types (axo-axonic, basket CCK+, bistratified, Ivy and QuadD-LM), which the reduced networks do not have; groups of more than 45 cells show 45 cells chosen at random. Light shading, cue (0 to 20~ms); dark shading, response window (10 to 20~ms). \textbf{(B)} Mean firing rate per cell of each class around the cue ($\pm$ SEM). \textbf{(C)} Reconstruction for each cue (dots) and its mean (bar). Reconstruction is the strict score of Section~\ref{sec:memory}, the values of Table~\ref{tab:storage}. \textbf{(D)} Assembly specificity: fraction of the cells of each assembly (columns) that were active in the response window when each pattern was cued (rows); Other, pyramidal cells outside all assemblies. Reduced networks: 30 cues (10 seeds, 3 patterns); full-scale model: 3 cues.}\label{fig:size}
\end{figure}

At every scale, half of a trained assembly recalled the rest (Table~\ref{tab:storage}; Figures~\ref{fig:storage}A--C and~\ref{fig:size}). Accuracy of retrieval was 1.000, 0.975, and 0.995 at $s = 10^{-4}$, $10^{-3}$, and $10^{-2}$, respectively, compared with 0.897 retrieval accuracy in the full-scale model using the same measure the authors used. Recall was confined to the cued group: Of 30 cues per scale, a single firing in a non-cued-group pyramidal cell occurred only once, in response to one cue at $s = 10^{-2}$. Retrieval precision was 1.000, 1.000, and 0.999 at the three scales, any loss came from uncued assembly cells that stayed silent.

\begin{table}[!htbp]
\caption{Storage and completion under the baseline protocol: three patterns, 50 presentations, half of each assembly cued. Reduced networks: mean $\pm$ SD over seeds 11 to 20. Weights: mean pyramidal-to-pyramidal weight within assemblies, seed 11; initial value 0.625. Reconstruction: the measure of \citet{kopsick2024}, which for the reduced networks equals the strict value. Cells in last training response: pyramidal cells active in the response window of the last training presentation, which can include cells outside the assembly. Full-scale cells in last training response: mean of its three patterns in the training run; its weights were not recorded.}\label{tab:storage}
\centering
\fontsize{9}{11}\selectfont
\begin{tabular}{>{\raggedright\arraybackslash}p{5.2cm} c c c c}
\toprule
\textbf{Measure} & \textbf{\textit{s} = 10\textsuperscript{\textminus{}4}} & \textbf{\textit{s} = 10\textsuperscript{\textminus{}3}} & \textbf{\textit{s} = 10\textsuperscript{\textminus{}2}} & \textbf{Full-scale model} \\
\midrule
Selected trial & 153 & 174 & 182 & -- \\
Neurons & 198 & 904 & 3,750 & 84,053 \\
Assembly size (cells) & 20 & 38 & 74 & 275 \\
Cued / uncued cells & 10 / 10 & 19 / 19 & 37 / 37 & 138 / 137 \\
Cells in last training response & 20.0 $\pm$ 0.0 & 38.07 $\pm$ 0.14 & 74.03 $\pm$ 0.11 & 275.7 \\
Within-assembly weight after 50 presentations & 14.1 & 10.3 & 20.7 & not recorded \\
Other PC-to-PC weight after 50 presentations & 0.66 & 0.63 & 0.64 & not recorded \\
Uncued cells recalled & 10.0 & 18.5 $\pm$ 0.4 & 36.8 $\pm$ 0.2 & 121.3 (114, 123, 127) \\
Off-target pyramidal cells & 0 & 0 & 0.03 $\pm$ 0.11 & 0 \\
Precision & 1.000 & 1.000 & 0.999 $\pm$ 0.003 & 1.000 \\
Recall & 1.000 & 0.975 $\pm$ 0.022 & 0.995 $\pm$ 0.005 & 0.886 \\
Reconstruction & 1.000 $\pm$ 0.000 & 0.975 $\pm$ 0.024 & 0.995 $\pm$ 0.005 & 0.897 (0.853, 0.911, 0.925) \\
\bottomrule
\end{tabular}
\end{table}

Training increased synaptic strengths for cell assemblies (Figure~\ref{fig:storage}D; Supplementary Figures~S1 and~S2). The average within assembly weight rose at least 16-fold over 50 presentations, while all other pyramidal-to-pyramidal synapses stayed near their initial value (Table~\ref{tab:storage}). No uncued cells responded to the cue after a single training cycle (Section~\ref{sec:3.2}) proving pattern storage and completion required training. In all networks, the cue suppressed activity in pyramidal cells outside the cued assembly, causing them to cease spiking within 10~ms of cue onset and to recover after cue offset (Figure~\ref{fig:size}B).

Recall in the partial-cue test was fast and synchronous. The cued cells fired after about 3~ms of cue onset, and the uncued cells of the assembly followed as a single volley. Their first spikes came 11.2, 9.7 and 10.9~ms after onset on average at $s = 10^{-4}$, $10^{-3}$ and $10^{-2}$. Before the cue, the same cells were nearly silent (0.01 to 0.02 spikes per cell in 30~ms). Recall therefore consisted of brief, cue-locked synchronous firing of the assembly, although the networks were only weakly periodic at rest (Section~\ref{sec:3.3}).

\subsection{Retrieval across protocol variations}\label{sec:3.2}

\begin{figure}[!htbp]
\begin{center}
\paperfig{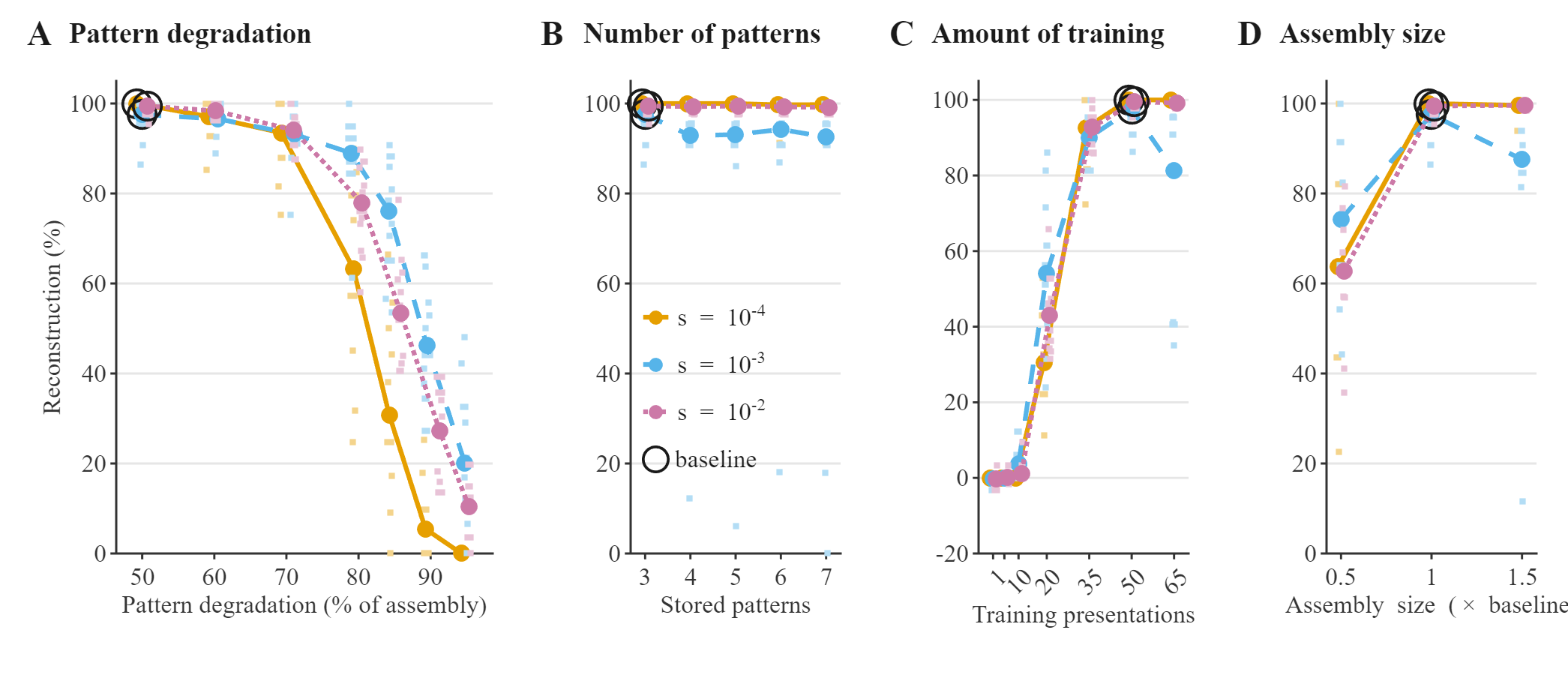}{Figure 4}
\end{center}
\caption{Retrieval across protocol variations. Reconstruction (strict score) at each scale when one element of the protocol was changed (Table~\ref{tab:tests}): pattern degradation, the share of the assembly left out of the cue \textbf{(A)}, number of stored patterns \textbf{(B)}, amount of training \textbf{(C)} and assembly size relative to the baseline assembly of each scale, 20, 38 and 74 cells \textbf{(D)}. Small dots are single cues, lines and large markers the mean, and the ring marks the baseline. Orange, $s = 10^{-4}$; blue, $s = 10^{-3}$; pink, $s = 10^{-2}$. Values and off-target activity in these tests are given in Supplementary Tables~S6 to~S8.}\label{fig:limits}
\end{figure}

Because reconstruction was successful or nearly successful for the default pipeline, we modified different aspects to identify where retrieval fails (Figure~\ref{fig:limits}; Supplementary Tables~S6 to S8). Seeds 11 to 15 were used in all experiments.

A weak cue produced an incomplete pattern yet almost never a wrong pattern. The mean number of off-target cells responding to the cue was at most 0.13 (Figure~\ref{fig:limits}A; Supplementary Table~S6). Accuracy in reconstructing the response was greater than 0.93 when up to 70\% of the assembly was removed at any size. In the full scale model, by contrast, reconstruction dropped steeply at 70\% and was weak at 95\% \citep[][Fig.~4b]{kopsick2024}.

Storing up to seven patterns left retrieval intact at $s = 10^{-4}$ and $s = 10^{-2}$, with reconstruction of at least 0.991 (Figure~\ref{fig:limits}B; Supplementary Table~S7).

At every scale, retrieval formed between 10 and 35 presentations and was near complete after 35 (Figure~\ref{fig:limits}C; Supplementary Table~S8). With more training than the baseline, the $s = 10^{-4}$ and $s = 10^{-2}$ networks kept their reconstruction (1.000 and 0.992 after 65 presentations), while the $s = 10^{-3}$ network fell to 0.814, with 1.07 off-target cells on average and up to 5 on one seed. The full-scale model reconstructed patterns partly after as few as 15 presentations and was strongest after 65 and 95 \citep[][Fig.~4a]{kopsick2024}.

When assemblies were tested on 0.5 and 1.5 times the trained size, with half of each assembly cued, half-size assemblies were completed only partly at every scale (Figure~\ref{fig:limits}D; Supplementary Table~S8).

\subsection{Resting activity}\label{sec:3.3}

When driven by only background noise, the reduced networks fired at rates close to those of the full-scale model (Table~\ref{tab:rest}). Activity was sustained in every population, and $S$ rose with size, from 0.889 at $s = 10^{-4}$ to 0.996 and 1.000. The lower value of the smallest network reflects its size: with 10 basket and 26 MFA ORDEN cells firing at about 1 to 10~Hz, some 66~ms bins contain no spike of a population by chance. The structural term $C$ was below 0.35 at every scale.

\begin{table}[!htbp]
\caption{Resting activity, measured with the same code at every scale. Reduced networks: mean $\pm$ SD over seeds 11 to 20. Full-scale model: one 5~s rest run with the background drive only (seed 10), scored with the same code as the reduced networks.}\label{tab:rest}
\centering
\fontsize{9}{11}\selectfont
\begin{tabular}{l c c c c c}
\toprule
\textbf{Measure} & \textbf{Target} & \textbf{\textit{s} = 10\textsuperscript{\textminus{}4}} & \textbf{\textit{s} = 10\textsuperscript{\textminus{}3}} & \textbf{\textit{s} = 10\textsuperscript{\textminus{}2}} & \textbf{Full-scale model} \\
\midrule
Pyramidal rate (Hz) & 0.42 & 0.46 $\pm$ 0.03 & 0.42 $\pm$ 0.02 & 0.43 $\pm$ 0.01 & 0.48 \\
Basket rate (Hz) & 8.2 & 9.66 $\pm$ 0.46 & 7.35 $\pm$ 0.44 & 8.61 $\pm$ 0.35 & 8.29 \\
MFA ORDEN rate (Hz) & 1.04 & 1.08 $\pm$ 0.08 & 0.99 $\pm$ 0.03 & 1.63 $\pm$ 0.01 & 1.36 \\
Sustained activity, $S$ & 1 & 0.889 $\pm$ 0.063 & 0.996 $\pm$ 0.014 & 1.000 $\pm$ 0.000 & 1.000 \\
Periodicity, $P$ & -- & 0.091 $\pm$ 0.020 & 0.141 $\pm$ 0.027 & 0.078 $\pm$ 0.021 & 0.349 \\
Firing-rate term, $F$ & 1 & 0.534 $\pm$ 0.191 & 0.785 $\pm$ 0.118 & 0.592 $\pm$ 0.070 & 0.461 \\
Structural term, $C$ & 1 & 0.312 & 0.093 & 0.170 & 1 (by construction) \\
Resting-state score, $B$ & -- & 0.477 $\pm$ 0.038 & 0.543 $\pm$ 0.015 & 0.507 $\pm$ 0.009 & 0.686 \\
\bottomrule
\end{tabular}
\end{table}

The full scale model had a distinct beta peak at 14.5~Hz, 6.1 times the fitted background, whereas the reduced networks' largest beta power was only 1.8 to 2.8 times the background, at frequencies that varied from seed to seed (Supplementary Figure~S3, Supplementary Table~S11). Theta power was also lower in the reduced networks (1.3 to 1.8 against 3.4), and gamma power was similar (2.3 to 2.4 against 2.0).

\subsection{What changes with network size}\label{sec:3.4}

The networks at all scales were found by the same search and selection rule. They were tested with the same protocol, so their differences come from size and from the parameters the search found for each (Methods, Table~\ref{tab:selected}).

Retrieval did not degrade with size. Under the baseline protocol every reduced network completed the cued pattern with reconstruction of at least 0.975 and essentially no off-target activity (Table~\ref{tab:storage}), and every one held above 0.93 with 70\% pattern degradation (Supplementary Table~S6). Larger networks needed more cued cells to complete a pattern but the same fraction of the assembly. With 22 to 424 times fewer neurons than the full-scale model, each reduced network completed patterns at least as well as the full-scale model.

\subsection{Activity cost}\label{sec:3.5}

\begin{figure}[!htbp]
\begin{center}
\paperfig{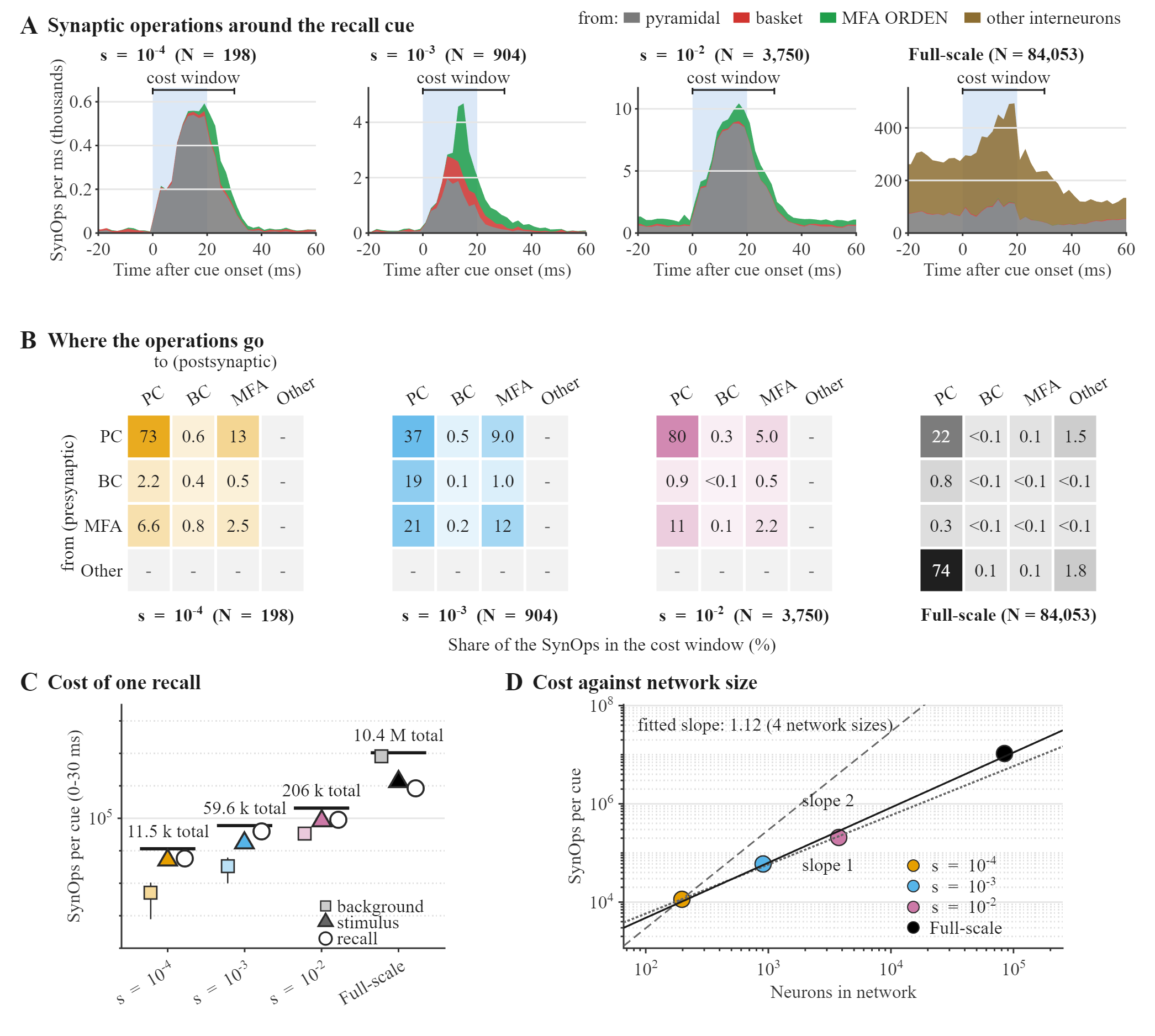}{Figure 5}
\end{center}
\caption{Cost of recall in synaptic operations (SynOps). \textbf{(A)} SynOps per millisecond around the cue by sending population, one network per column; the bar marks the 30~ms cost window. Network colors as in Figure~\ref{fig:size}. \textbf{(B)} Share of the SynOps in the cost window by presynaptic (rows) and postsynaptic (columns) population, in percent; PC, pyramidal cells; BC, basket cells; MFA, MFA ORDEN cells; Other, the five interneuron types absent from the reduced model. \textbf{(C)} Cost of one recall, split into background (pre-cue rate), stimulus (cued pyramidal cells during the cue) and recall (the rest of the evoked activity); horizontal bars give the total. \textbf{(D)} SynOps per cue against the number of neurons, with a fitted power law (slope 1.12) and reference lines of slope 1 and 2. Reduced networks: mean over 30 cues; full-scale model: mean over 3 cues (Supplementary Table~S9).}\label{fig:cost}
\end{figure}

Reduced networks can learn and store information with fewer synapses than a large network (Table~\ref{tab:size}, Figure~\ref{fig:cost}). The reduced networks had 1.6 to 2.2 times fewer synaptic interactions at rest than the number of synapses. The rate of synaptic interaction per synapse was lower in the reduced network than in the large network, 0.67 to 0.95 interactions per second versus 1.50 interactions per second (Table~\ref{tab:size}).

\begin{table}[!htbp]
\caption{Size and resting activity. Reduced networks: mean $\pm$ SD over seeds 11 to 20. In brackets: full-scale value divided by the reduced value. Full-scale spikes and synaptic events: the 5~s rest run, all eight cell types, with the mean fan-out of each cell type in the network as built.}\label{tab:size}
\centering\setlength{\tabcolsep}{3.5pt}
\fontsize{9}{11}\selectfont
\begin{tabular}{>{\raggedright\arraybackslash}p{2.9cm} c c c c}
\toprule
\textbf{Measure} & \textbf{\textit{s} = 10\textsuperscript{\textminus{}4}} & \textbf{\textit{s} = 10\textsuperscript{\textminus{}3}} & \textbf{\textit{s} = 10\textsuperscript{\textminus{}2}} & \textbf{Full-scale model} \\
\midrule
Neurons & 198 (424$\times$) & 904 (93$\times$) & 3,750 (22$\times$) & 84,053 \\
Synapses & 18,443 (9,543$\times$) & 184,130 (956$\times$) & 1,852,950 (95$\times$) & $1.76 \times 10^{8}$ \\
Spikes per second & 200 $\pm$ 9 (571$\times$) & 507 $\pm$ 16 (225$\times$) & 2,067 $\pm$ 29 (55$\times$) & $1.14 \times 10^{5}$ \\
Synaptic events per second & 17,534 $\pm$ 787 (15,078$\times$) & 133,146 $\pm$ 4,379 (1,986$\times$) & 1,239,064 $\pm$ 13,767 (213$\times$) & $2.64 \times 10^{8}$ \\
Events per synapse per second & 0.95 & 0.72 & 0.67 & 1.50 \\
\bottomrule
\end{tabular}
\end{table}

One recall event, the total number of synaptic operations within 30~ms of a cue, was 904, 175, and 51 times lower for $s = 10^{-4}$, $10^{-3}$, and $10^{-2}$, respectively, than in the full-scale model (Figure~\ref{fig:cost}C; Supplementary Table~S9). The cost of recall events grew faster than the number of neurons (log-log slope of 1.12; Figure~\ref{fig:cost}D). The increased cost of recall in the full-scale network was due to background activity. It made up 79\% of the cost per recall against only 4\% to 16\% in the reduced networks.

The interneuron composition the search chose, rather than size, determined which cells in the network sent synaptic operations (Figure~\ref{fig:cost}B; Supplementary Table~S9). Pyramidal cells sent most synaptic operations at $s = 10^{-4}$ and $s = 10^{-2}$. At $s = 10^{-3}$, the network configuration with the highest proportion of MFA ORDEN cells per pyramidal cell, MFA ORDEN and basket cells sent about half of the synaptic operations. In the full-scale model, interneuron types not represented in the reduced model sent three quarters of the synaptic operations.

\section{Discussion}\label{sec:4}

\subsection{Main findings}\label{sec:4.1}

One optimization approach applied at three different scales produced CA3 networks with 198, 904, and 3,750 neurons that could perform partial pattern completion after storing them with STDP. Pattern completion accuracy in the smaller networks (1.000, 0.975, and 0.995) was equal to or better than that reported by \citet{kopsick2024} for a large network which we simulated and measured using the same accuracy metrics for their large network, and found little off-assembly activity in the simulation. All reduced networks reached accuracies of at least 0.93 even with 70\% pattern degradation. Pyramidal and basket cell resting rates in the smaller networks were similar to those in the full scale network.

These findings are qualified by three further results. The first is, selection on held-out seeds replaced the best search trial at two of the three reduction scales (Section~\ref{sec:4.2}). Second, behavior outside the trained protocol depended on the solution found by the search algorithm (Section~\ref{sec:4.4}). Third, each recall required 51 to 904 times fewer synaptic operations in the smaller networks than in the full-scale network mostly because there is less background activity in the smaller networks.

\subsection{Selection using withheld seeds}\label{sec:4.2}

After candidates are tested on a single seed, the search chose the best candidate to be the search output. Testing the top three search outputs across five seeds revealed that, at two levels of scales, the best search trial was not the best at other seeds (Table~\ref{tab:selected}). For instance, the best search output, trial 124, at $s = 10^{-4}$, fell to a joint score of 0.704 on one selection seed and was surpassed by trial 153. At $s = 10^{-3}$, the best search output recruited 11.7 mean off-target cells at one seed and was surpassed by trial 174. The best search output was also the best for held-out seeds only at $s = 10^{-2}$. Therefore, selecting a network based on a single seed will overestimate its performance. Testing and reporting on further sets of seeds keeps the reported numbers independent of both the search and the selection.

\subsection{Retrieval in smaller networks compared with the full-scale model}\label{sec:4.3}

That networks with 22--424 times fewer neurons performed as well as or better than the full-scale network on a memory recall task is surprising, as the smaller networks include only three of eight neuron types found in the full-scale network. We propose three explanations for this result. First, we optimized synaptic plasticity parameters for each network size, whereas the full-scale network was simulated using parameter values published by the original authors. Second, assemblies represent a larger percentage of pyramidal neurons in the smaller networks (2.1\%--12.3\% vs. 0.36\%; Methods, Table~\ref{tab:scales}), receiving a larger fraction of its recurrent input from assembly neurons than non assembly neurons (Supplementary Table~S10). Third, background activity is much higher in the full-scale network, although mostly due to the presence of five interneuron types not included in the smaller networks (Section~\ref{sec:4.5}), which competes with recall of the learned pattern.

These results align with those of \citet{sammons2024}, who reported that connectivity, strength of recurrent connections and the number of assembly neurons influenced pattern completion in their models while network size has less influence. Network size did not influence pattern completion in our models (Figure~\ref{fig:size}C). The total number of recurrent inputs to a pyramidal cell differed 24-fold across the networks (79 to 1,890), but the number of inputs from its own assembly was similar at every scale (7.6 to 9.7 in the reduced networks and 6.9 in the full-scale model; Supplementary Table~S10). Assembly size also mattered, as in their study: the networks completed assemblies of half the baseline size only partly (reconstruction 0.63 to 0.74; Section~\ref{sec:3.2}). This leads us to believe that recurrent input from the assembly matters more than the network size.

In all network models, a recall cue inhibited pyramidal cells outside the recalled cell assembly from firing (Figure~\ref{fig:size}B). This common feature of the models suggests that inhibition from cue-activated neurons rather than by the specific types of inhibitory neurons providing inhibition keeps the recall confined to the cued assembly. Key differences between models included the amount of cue information needed for recall.

The models differ in their resting activity. Beta oscillations at 16~Hz were present in the \citet{kopsick2023} model. \citet{kilgore2026} calibrated their reduced network to match this synchronous state. The average membrane potential of pyramidal neurons in the \citet{kopsick2024} model shows a beta peak near 14.5~Hz ($P = 0.349$). It is about six times above the background spectrum compared to about three times in the reduced models. Since recall performance in the reduced network models was equal or better than in the full-scale network, we are led to believe beta-range oscillations during rest are not necessary for pattern completion in these models. Instead pattern completion was accompanied by a short burst of synchronous activity in which non cued assembly cells were coactivated roughly at about 10~ms after first cue presentation. The full scale reference is less certain than the reduced networks as it comes from a single network built from one random seed with one cue per pattern so its reconstruction of 0.897 is the mean of only three values (0.853, 0.911 and 0.925; SD 0.038). We tested each reduced network with 30 cues across ten independently built networks (Table~\ref{tab:storage}). Differences of a few percentage points between them are within the spread of the three full-scale cues and should not be over-interpreted.

\subsection{Behavior outside the trained protocol depends on the solution}\label{sec:4.4}

The search evaluated network performance for three stored patterns at 50 presentations and half of each assembly cued. The search did not optimize performance for other settings. However, networks with $s = 10^{-4}$ and $s = 10^{-2}$ successfully retrieved all stored patterns for up to seven patterns, 65 presentations and 1.5 times larger assembly sizes. A network with intermediate size $s = 10^{-3}$ retrieved patterns from the weakest cues but retrieved them less completely under all three variations. The likely reason is the plasticity rule. The STDP time constant for this network, 1.99~ms, is on the low end of the search range whereas the other two scales have time constants of 18.5 and 13.7~ms. A narrow timing window concentrates potentiation on near synchronous spike pairs enabling assembly to complete from weak cues. However, it also lets more patterns or more training potentiate synapses onto cells outside the assembly.

The neuron parameters matter as well. We saw this when reduced networks with the 2023 parameters stored patterns but failed to complete them. The pyramidal cell parameter sets of \citet{kopsick2023} and \citet{kopsick2024} differ in how quickly the cell responds to brief input. The 2023 cell has a 3.6-fold larger capacitance (366 versus 102~pF) and integrates input slowly. In single-cell simulations with current pulses, it fired for any sustained depolarizing current, but only after delays of tens to hundreds of milliseconds. It needed about four times more charge than the 2024 cell to fire within 10~ms of a 1~ms pulse (17.5 versus 4.4~pC). Training stimulates every assembly cell directly, but completion requires uncued cells to fire within 10 to 20~ms of the cue in response to recurrent input alone.

\subsection{Cost of recall}\label{sec:4.5}

A recall in the smaller networks used from 51 to 904 times fewer synaptic operations than a recall in the full-scale network. Synaptic operations rose roughly linearly with network size, with a slope of 1.12 (Figure~\ref{fig:cost}D). Most of the difference in synaptic operations between the full-scale and smaller networks was not due to recall itself but rather due to difference in background activity and interneuron types. Three quarters of the synaptic events in the full-scale network involved the five interneuron types not present in the reduced networks. In contrast, the reduced networks spend most of their operation on the cue and the recalled pattern.

Similar considerations apply to neuromorphic hardware, where most of the power cost of event-based processing comes from delivering spikes to synapses. Metrics measuring synaptic computations, which are reported as performance metrics in the NeuroBench benchmark suite \citep{yik2025}, can be used to estimate the energy required to recall patterns on different neuromorphic hardware platforms, scaled by a factor specific to each platform. The $s = 10^{-4}$ network has the same neuron types and nearly the same size as the network implemented by \citet{kilgore2026} (198 neurons and 18,443 synapses in the $s = 10^{-4}$ network, compared with 179 neurons and 17,996 synapses in their network) and could be implemented on the same hardware platform, although one has to note this network has a much lower background firing rate and is asynchronous rather than the synchronous state they targeted. The plasticity rule will also need to be implemented.

The lower recall cost and robustness to missing input makes these networks suitable for edge computing devices which must run on low power and often receive incomplete or corrupt input from sensors.

\subsection{Limitations}\label{sec:4.6}

One implication for experimental design is that performance with the trained protocol is not a reliable predictor of generalization. It should not be the only measure used for assessment, so evaluation should also use other measures, such as those in Section~\ref{sec:3.2}. Another is that, if generalization is sought, it can be added to the objective, for instance, by scoring a second pattern load or level of pattern degradation, or by narrowing the plasticity ranges.

Although the CA3 region of the hippocampus supports several functions, here we focused on pattern completion from simple cues, and we optimized the scaled networks for this behavior; we did not test how scaling affects any other function of the CA3 model, other forms of plasticity, or other cue and training protocols. However, these results suggest the potential of custom-designed networks, derived from biologically inspired models and targeted at a specific application, such as processing sensor data in noisy edge environments.

We counted cost in synaptic operations as a proxy for measured energy, and did not run the networks on neuromorphic hardware (Section~\ref{sec:4.5}).

\section{Conclusion}

We reduced a biologically constrained CA3 spiking model at three scales, to 198 to 3,750 neurons, and the reduced networks kept its ability to store patterns and complete them from partial cues. They completed patterns from half cues at least as accurately as the 84,053-neuron model, tolerated up to 70\% pattern degradation, and needed 51 to 904 times fewer synaptic operations per recall. We used a joint optimization of resting activity, firing rates and memory to obtain these networks. Associative memory in these CA3 models therefore does not require a large number of neurons, and compact, biologically grounded networks of this kind are practical tools for studying memory mechanisms and candidates for low-power neuromorphic memory.

\section*{Data and Code Availability}

The code used in this study is available on GitHub (\url{https://github.com/ribkatam/ca3-memory-reduced-scales}), and the simulation outputs and the CARLsim build used are archived on Zenodo (\url{https://doi.org/10.5281/zenodo.25097716}).

\section*{Acknowledgments}

The authors acknowledge the use of high-performance computing resources for the simulations in this work.

\section*{Funding}

This work was supported by the U.S. Department of Energy, Office of Science, under Grant No. DE-SC0025567.

\section*{Author Contributions}

G.C.A. conceived and supervised the project. J.A.K. developed the network scaling method and provided its code. R.T.T. proposed the joint optimization of resting activity, firing rates and memory, designed the study across scales and its evaluation, wrote the optimization, simulation and analysis code, ran all simulations, performed all analyses, prepared the figures and wrote the manuscript. All authors edited the manuscript.

\section*{Competing Interests}

The authors declare that the research was conducted in the absence of any commercial or financial relationships that could be construed as a potential conflict of interest.

\bibliographystyle{plainnat}
\bibliography{references}

\section{Supplementary Tables}

Supplementary Tables~S1 and~S5 give the neuron and short-term plasticity parameters (Sections~2.2 and~2.3 of the main text). Supplementary Tables~S2 to~S4 give the connections of the networks selected at $s = 10^{-4}$, $10^{-3}$ and $10^{-2}$ (Section~2.1). Supplementary Tables~S6 to~S9 give the values plotted in Figures~4 and~5C of the main text. Supplementary Figures~S1 and~S2 show, for $s = 10^{-3}$ and $s = 10^{-2}$, the weights that Figure~2D shows for $s = 10^{-4}$. Supplementary Table~S10 gives the recurrent input to a pyramidal cell at each scale (Section~4.3 of the main text). Supplementary Figure~S3 and Supplementary Table~S11 give the resting-state power spectra of the networks and their peaks in each frequency band (Section~3.3 of the main text).

\begin{table}[!htbp]
\caption{Izhikevich parameters (Kopsick et al., 2024).}
\centering
\fontsize{9}{11}\selectfont
\begin{tabular}{l r r r r r r r r r}
\toprule
\textbf{Neuron type} & \textbf{$k$} & \textbf{$a$} & \textbf{$b$} & \textbf{$d$} & \textbf{$C$ (pF)} & \textbf{$v_r$ (mV)} & \textbf{$v_t$ (mV)} & \textbf{$c$ (mV)} & \textbf{$v_{\mathrm{peak}}$ (mV)} \\
\midrule
Pyramidal & 1.54 & 0.008 & -35.78 & 235 & 102 & -63.12 & -23.96 & -38.70 & 36.40 \\
Basket & 0.995 & 0.004 & 9.264 & -6 & 45 & -57.506 & -23.379 & -47.556 & 18.455 \\
MFA ORDEN & 1.380 & 0.008 & 12.933 & 0 & 209 & -57.076 & -39.102 & -40.681 & 16.313 \\
\bottomrule
\end{tabular}
\end{table}

\begin{table}[!htbp]
\caption{Selected network at $s = 10^{-4}$: connection probability, initial weight and fast synaptic gain of each pathway.}
\centering
\fontsize{9}{11}\selectfont
\begin{tabular}{l c c c}
\toprule
\textbf{Pathway} & \textbf{Connection probability} & \textbf{Initial weight} & \textbf{Fast synaptic gain} \\
\midrule
Pyramidal to Pyramidal & 0.4873 & 0.625 & 0.4644 \\
Pyramidal to Basket & 0.0635 & 0.750 & 3.3025 \\
Pyramidal to MFA ORDEN & 0.5657 & 0.750 & 1.0929 \\
Basket to Pyramidal & 0.3612 & 0.750 & 7.1510 \\
Basket to Basket & 0.9250 & 1.000 & 1.5661 \\
Basket to MFA ORDEN & 0.5524 & 1.000 & 9.0359 \\
MFA ORDEN to Pyramidal & 0.3704 & 0.750 & 3.9013 \\
MFA ORDEN to Basket & 0.7643 & 1.000 & 1.3491 \\
MFA ORDEN to MFA ORDEN & 0.8727 & 1.000 & 5.7398 \\
\bottomrule
\end{tabular}
\end{table}

\begin{table}[!htbp]
\caption{Selected network at $s = 10^{-3}$ (trial 174): connection probability, initial weight and fast synaptic gain of each pathway.}
\centering
\fontsize{9}{11}\selectfont
\begin{tabular}{l c c c}
\toprule
\textbf{Pathway} & \textbf{Connection probability} & \textbf{Initial weight} & \textbf{Fast synaptic gain} \\
\midrule
Pyramidal to Pyramidal & 0.2005 & 0.625 & 1.0308 \\
Pyramidal to Basket & 0.3207 & 0.750 & 4.3912 \\
Pyramidal to MFA ORDEN & 0.2592 & 0.750 & 3.5386 \\
Basket to Pyramidal & 0.9350 & 0.750 & 0.7132 \\
Basket to Basket & 0.7505 & 1.000 & 15.0570 \\
Basket to MFA ORDEN & 0.2576 & 1.000 & 4.8491 \\
MFA ORDEN to Pyramidal & 0.2060 & 0.750 & 6.5590 \\
MFA ORDEN to Basket & 0.2536 & 1.000 & 1.0048 \\
MFA ORDEN to MFA ORDEN & 0.6182 & 1.000 & 2.3182 \\
\bottomrule
\end{tabular}
\end{table}

\begin{table}[!htbp]
\caption{Selected network at $s = 10^{-2}$ (trial 182): connection probability, initial weight and fast synaptic gain of each pathway.}
\centering
\fontsize{9}{11}\selectfont
\begin{tabular}{l c c c}
\toprule
\textbf{Pathway} & \textbf{Connection probability} & \textbf{Initial weight} & \textbf{Fast synaptic gain} \\
\midrule
Pyramidal to Pyramidal & 0.1195 & 0.625 & 0.3617 \\
Pyramidal to Basket & 0.0687 & 0.750 & 1.1119 \\
Pyramidal to MFA ORDEN & 0.1115 & 0.750 & 1.4595 \\
Basket to Pyramidal & 0.1070 & 0.750 & 2.7905 \\
Basket to Basket & 0.6905 & 1.000 & 0.0027 \\
Basket to MFA ORDEN & 0.8743 & 1.000 & 0.6541 \\
MFA ORDEN to Pyramidal & 0.2884 & 0.750 & 2.0303 \\
MFA ORDEN to Basket & 0.6159 & 1.000 & 9.1172 \\
MFA ORDEN to MFA ORDEN & 0.8765 & 1.000 & 6.7465 \\
\bottomrule
\end{tabular}
\end{table}

\begin{table}[!htbp]
\caption{Short-term plasticity parameters by pathway.}
\centering
\fontsize{9}{11}\selectfont
\begin{tabular}{l c c c c}
\toprule
\textbf{Pathway} & \textbf{$U$} & \textbf{$\tau_u$ (ms)} & \textbf{$\tau_x$ (ms)} & \textbf{Decay (ms)} \\
\midrule
Pyramidal to Pyramidal & 0.270 & 21.4 & 318.5 & 7.55 \\
Pyramidal to Basket & 0.221 & 21.2 & 691.4 & 3.97 \\
Pyramidal to MFA ORDEN & 0.196 & 29.0 & 445.0 & 5.95 \\
Basket to Pyramidal & 0.228 & 16.7 & 384.3 & 7.64 \\
Basket to Basket & 0.269 & 11.2 & 689.5 & 3.01 \\
Basket to MFA ORDEN & 0.241 & 19.6 & 581.9 & 5.23 \\
MFA ORDEN to Pyramidal & 0.216 & 20.6 & 496.0 & 7.15 \\
MFA ORDEN to Basket & 0.250 & 15.7 & 759.1 & 3.90 \\
MFA ORDEN to MFA ORDEN & 0.228 & 22.5 & 642.1 & 5.53 \\
\bottomrule
\end{tabular}
\end{table}

\begin{table}[!htbp]
\caption{Strict reconstruction against pattern degradation, mean $\pm$ SD over seeds 11 to 15. Cued cells in brackets. Cued cells are whole numbers, so the pattern degradation differs slightly between scales (at $s = 10^{-2}$: 50, 59, 70, 80, 85, 91 and 95\%).}
\centering
\fontsize{9}{11}\selectfont
\begin{tabular}{l c c c}
\toprule
\textbf{Pattern degradation} & \textbf{\textit{s} = 10\textsuperscript{\textminus{}4} (20 cells)} & \textbf{\textit{s} = 10\textsuperscript{\textminus{}3} (38 cells)} & \textbf{\textit{s} = 10\textsuperscript{\textminus{}2} (74 cells)} \\
\midrule
50\% & 1.000 $\pm$ 0.000 (10) & 0.982 $\pm$ 0.020 (19) & 0.995 $\pm$ 0.004 (37) \\
60\% & 0.971 $\pm$ 0.021 (8) & 0.966 $\pm$ 0.022 (15) & 0.984 $\pm$ 0.007 (30) \\
70\% & 0.935 $\pm$ 0.034 (6) & 0.932 $\pm$ 0.029 (11) & 0.941 $\pm$ 0.018 (22) \\
80\% & 0.633 $\pm$ 0.131 (4) & 0.890 $\pm$ 0.052 (8) & 0.779 $\pm$ 0.039 (15) \\
85\% & 0.307 $\pm$ 0.040 (3) & 0.761 $\pm$ 0.103 (6) & 0.535 $\pm$ 0.069 (11) \\
90\% & 0.055 $\pm$ 0.032 (2) & 0.462 $\pm$ 0.091 (4) & 0.272 $\pm$ 0.029 (7) \\
95\% & 0.000 $\pm$ 0.000 (1) & 0.202 $\pm$ 0.097 (2) & 0.104 $\pm$ 0.034 (4) \\
\bottomrule
\end{tabular}
\end{table}

\begin{table}[!htbp]
\caption{Strict reconstruction against the number of stored patterns, mean $\pm$ SD over seeds 11 to 15. Share of pyramidal cells in an assembly in brackets.}
\centering
\fontsize{9}{11}\selectfont
\begin{tabular}{l c c c}
\toprule
\textbf{Patterns} & \textbf{\textit{s} = 10\textsuperscript{\textminus{}4}} & \textbf{\textit{s} = 10\textsuperscript{\textminus{}3}} & \textbf{\textit{s} = 10\textsuperscript{\textminus{}2}} \\
\midrule
3 & 1.000 $\pm$ 0.000 (37\%) & 0.982 $\pm$ 0.020 (15\%) & 0.995 $\pm$ 0.004 (6\%) \\
4 & 1.000 $\pm$ 0.000 (49\%) & 0.928 $\pm$ 0.092 (20\%) & 0.993 $\pm$ 0.005 (8\%) \\
5 & 1.000 $\pm$ 0.000 (62\%) & 0.931 $\pm$ 0.068 (25\%) & 0.994 $\pm$ 0.002 (11\%) \\
6 & 0.997 $\pm$ 0.006 (74\%) & 0.942 $\pm$ 0.060 (30\%) & 0.992 $\pm$ 0.004 (13\%) \\
7 & 0.998 $\pm$ 0.006 (86\%) & 0.926 $\pm$ 0.059 (35\%) & 0.991 $\pm$ 0.006 (15\%) \\
Off-target cells with 7 patterns & 0.03 & 0.77 & 0.06 \\
\bottomrule
\end{tabular}
\end{table}

\begin{table}[!htbp]
\caption{Strict reconstruction against training and assembly size, mean $\pm$ SD over seeds 11 to 15. Assembly sizes: 10, 20 and 30 cells at $s = 10^{-4}$; 19, 38 and 57 at $s = 10^{-3}$; 37, 74 and 111 at $s = 10^{-2}$.}
\centering
\fontsize{9}{11}\selectfont
\begin{tabular}{l c c c}
\toprule
\textbf{Condition} & \textbf{\textit{s} = 10\textsuperscript{\textminus{}4}} & \textbf{\textit{s} = 10\textsuperscript{\textminus{}3}} & \textbf{\textit{s} = 10\textsuperscript{\textminus{}2}} \\
\midrule
1 presentation & 0.000 $\pm$ 0.000 & -0.002 $\pm$ 0.005 & -0.003 $\pm$ 0.007 \\
5 presentations & 0.000 $\pm$ 0.000 & 0.000 $\pm$ 0.000 & 0.001 $\pm$ 0.006 \\
10 presentations & 0.000 $\pm$ 0.000 & 0.037 $\pm$ 0.017 & 0.011 $\pm$ 0.013 \\
20 presentations & 0.305 $\pm$ 0.031 & 0.540 $\pm$ 0.044 & 0.430 $\pm$ 0.050 \\
35 presentations & 0.927 $\pm$ 0.035 & 0.901 $\pm$ 0.024 & 0.928 $\pm$ 0.026 \\
50 presentations (baseline) & 1.000 $\pm$ 0.000 & 0.982 $\pm$ 0.020 & 0.995 $\pm$ 0.004 \\
65 presentations & 1.000 $\pm$ 0.000 & 0.814 $\pm$ 0.071 & 0.992 $\pm$ 0.008 \\
Half-size assembly & 0.638 $\pm$ 0.083 & 0.743 $\pm$ 0.080 & 0.628 $\pm$ 0.070 \\
Trained size & 1.000 $\pm$ 0.000 & 0.982 $\pm$ 0.020 & 0.995 $\pm$ 0.004 \\
One and a half times & 0.996 $\pm$ 0.009 & 0.875 $\pm$ 0.132 & 0.996 $\pm$ 0.006 \\
\bottomrule
\end{tabular}
\end{table}

\begin{table}[!htbp]
\caption{SynOps of one recall, 0 to 30~ms after cue onset. Reduced networks: mean $\pm$ SD over 30 cues (10 seeds, 3 patterns); full-scale model: mean of 3 cues. Background: events in the 30~ms before the cue. Stimulus: events from cued pyramidal cells during the cue. Recall: the remainder. Source shares: events in the window by sending population (Figure~5B). Full-scale fan-out: mean outgoing connections of each cell type in the network as built.}
\centering
\fontsize{9}{11}\selectfont
\begin{tabular}{l c c c c}
\toprule
\textbf{Component} & \textbf{\textit{s} = 10\textsuperscript{\textminus{}4}} & \textbf{\textit{s} = 10\textsuperscript{\textminus{}3}} & \textbf{\textit{s} = 10\textsuperscript{\textminus{}2}} & \textbf{Full-scale model} \\
\midrule
Spikes in the window & 123 $\pm$ 4 & 242 $\pm$ 12 & 423 $\pm$ 14 & 4,543 \\
Background & 508 $\pm$ 253 & 3,289 $\pm$ 1,380 & 33,269 $\pm$ 4,203 & $8.28 \times 10^{6}$ \\
Stimulus & 5,208 $\pm$ 272 & 17,347 $\pm$ 685 & 83,758 $\pm$ 2,673 & $1.32 \times 10^{6}$ \\
Recall & 5,814 $\pm$ 397 & 38,980 $\pm$ 4,438 & 89,057 $\pm$ 7,946 & $0.83 \times 10^{6}$ \\
Total & 11,530 $\pm$ 412 & 59,617 $\pm$ 4,176 & 206,084 $\pm$ 7,422 & $1.04 \times 10^{7}$ \\
Full-scale total ÷ total & 904 & 175 & 51 & 1 \\
From pyramidal cells & 87\% & 47\% & 85\% & 23\% \\
From basket cells & 3\% & 20\% & 1\% & 1\% \\
From MFA ORDEN cells & 10\% & 33\% & 13\% & 0.3\% \\
From types absent from the reduced model & -- & -- & -- & 76\% \\
\bottomrule
\end{tabular}
\end{table}

\begin{table}[!htbp]
\caption{Recurrent input to a pyramidal cell at each scale. Expected values from the pyramidal-to-pyramidal connection probability $p$ of each selected network (Supplementary Tables~S2 to~S4), the number of pyramidal cells $N$ and the assembly size $A$ (Table~1 of the main text). Full-scale model: $p$ is its 142,426,276 pyramidal-to-pyramidal synapses divided by $N^2$.}
\centering
\fontsize{9}{11}\selectfont
\begin{tabular}{>{\raggedright\arraybackslash}p{7.4cm} c c c c}
\toprule
\textbf{Measure} & \textbf{\textit{s} = 10\textsuperscript{\textminus{}4}} & \textbf{\textit{s} = 10\textsuperscript{\textminus{}3}} & \textbf{\textit{s} = 10\textsuperscript{\textminus{}2}} & \textbf{Full-scale model} \\
\midrule
Pyramidal-to-pyramidal connection probability, $p$ & 0.487 & 0.201 & 0.120 & 0.025 \\
Recurrent inputs per pyramidal cell, $pN$ & 79 & 151 & 418 & 1,890 \\
Inputs from its own assembly, $pA$ & 9.7 & 7.6 & 8.8 & 6.9 \\
Share of recurrent inputs from its own assembly, $A/N$ & 12.3\% & 5.0\% & 2.1\% & 0.36\% \\
\bottomrule
\end{tabular}
\end{table}

\begin{table}[!htbp]
\caption{Peaks of the resting-state power spectra (Supplementary Figure~S3). Mean membrane potential of the recorded pyramidal cells over the last 2~s of the 5~s rest run, with the computation of the periodicity term $P$ (Section~2.8 of the main text): in each band, the frequency at which the smoothed power is largest relative to the fitted background spectrum, and that ratio. Reduced networks: mean $\pm$ SD over seeds 11 to 20; full-scale model: one rest run (seed 10).}
\centering
\fontsize{9}{11}\selectfont
\begin{tabular}{>{\raggedright\arraybackslash}p{5.2cm} c c c c}
\toprule
\textbf{Measure} & \textbf{\textit{s} = 10\textsuperscript{\textminus{}4}} & \textbf{\textit{s} = 10\textsuperscript{\textminus{}3}} & \textbf{\textit{s} = 10\textsuperscript{\textminus{}2}} & \textbf{Full-scale model} \\
\midrule
Periodicity, $P$ & 0.091 $\pm$ 0.020 & 0.141 $\pm$ 0.027 & 0.078 $\pm$ 0.021 & 0.349 \\
Theta (4 to 12~Hz): peak frequency (Hz) & 8.9 $\pm$ 2.1 & 10.8 $\pm$ 0.9 & 9.7 $\pm$ 2.3 & 11.5 \\
\quad peak / background & 1.52 $\pm$ 0.43 & 1.84 $\pm$ 0.46 & 1.27 $\pm$ 0.33 & 3.43 \\
Beta (13 to 25~Hz): peak frequency (Hz) & 17.8 $\pm$ 3.3 & 17.4 $\pm$ 3.3 & 21.7 $\pm$ 3.4 & 14.5 \\
\quad peak / background & 2.00 $\pm$ 0.40 & 2.80 $\pm$ 0.55 & 1.84 $\pm$ 0.29 & 6.11 \\
Gamma (25 to 100~Hz): peak frequency (Hz) & 43.0 $\pm$ 19.4 & 38.2 $\pm$ 10.4 & 34.2 $\pm$ 10.0 & 45.0 \\
\quad peak / background & 2.28 $\pm$ 0.32 & 2.31 $\pm$ 0.33 & 2.35 $\pm$ 0.28 & 2.03 \\
\bottomrule
\end{tabular}
\end{table}

\clearpage
\section{Supplementary Figures}

\begin{figure}[!ht]
\begin{center}
\paperfig{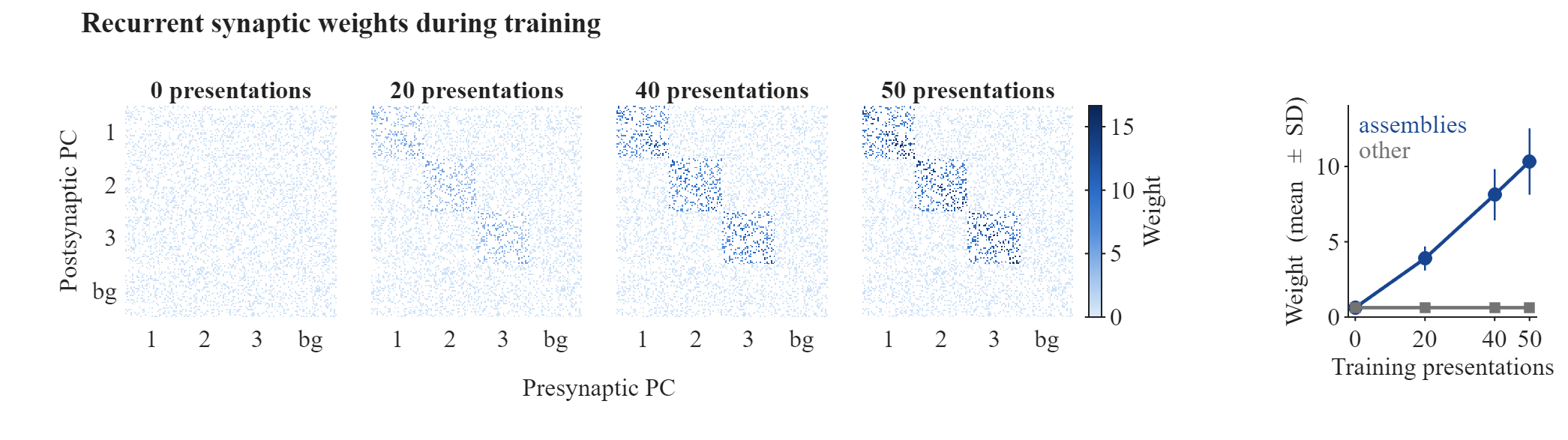}{Figure S1}
\end{center}
\caption{Recurrent PC-to-PC weights during training at $s = 10^{-3}$ (trial 174, seed 11), as Figure~2D of the main text shows for $s = 10^{-4}$: weights after 0, 20, 40 and 50 presentations, for the cells of the three assemblies and an equal number of evenly spaced other pyramidal cells; right, mean weight ($\pm$ SD) within the assemblies and for all other PC-to-PC synapses; after 50 presentations 10.3 and 0.63. The activity in the three phases at this scale is in Figure~2B of the main text.}\label{fig:S1}
\end{figure}

\begin{figure}[!ht]
\begin{center}
\paperfig{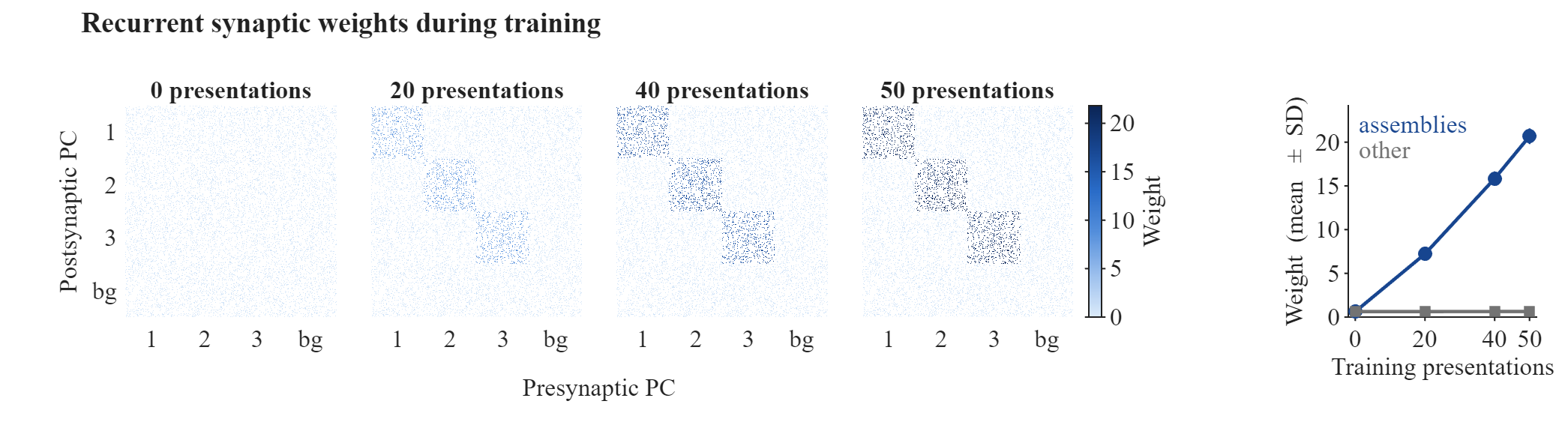}{Figure S2}
\end{center}
\caption{Recurrent PC-to-PC weights during training at $s = 10^{-2}$ (trial 182, seed 11), as Figure~2D of the main text shows for $s = 10^{-4}$: weights after 0, 20, 40 and 50 presentations, for the cells of the three assemblies and an equal number of evenly spaced other pyramidal cells; right, mean weight ($\pm$ SD) within the assemblies and for all other PC-to-PC synapses; after 50 presentations 20.7 and 0.64. The activity in the three phases at this scale is in Figure~2C of the main text.}\label{fig:S2}
\end{figure}

\begin{figure}[!ht]
\begin{center}
\paperfig{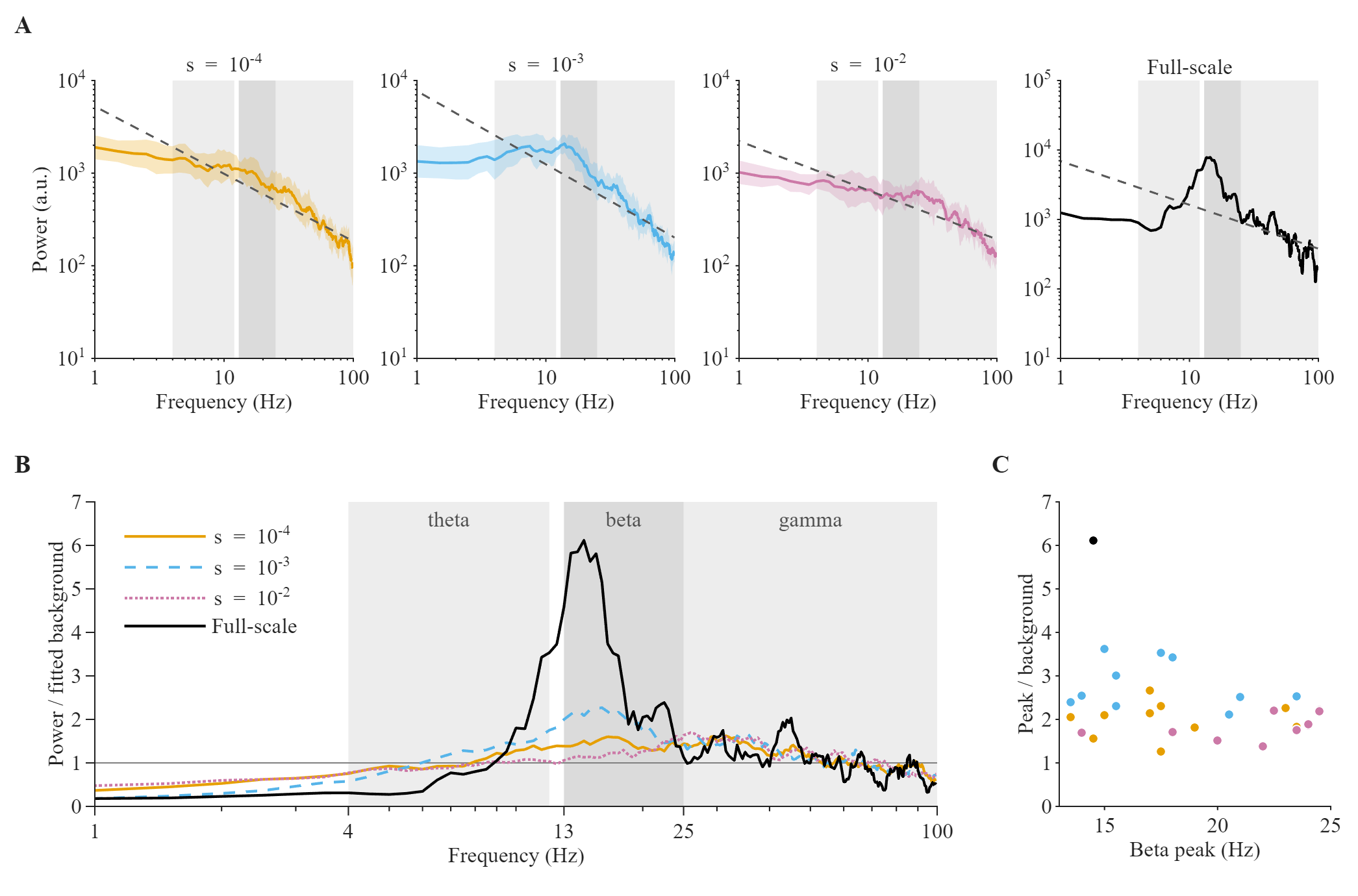}{Figure S3}
\end{center}
\caption{Resting-state power spectra. \textbf{(A)} Power spectrum of the mean membrane potential of the recorded pyramidal cells over the last 2~s of the 5~s rest run, smoothed over 10 adjacent frequency bins, as used for the periodicity term $P$ (Section~2.8 of the main text); reduced networks: mean $\pm$ SD over seeds 11 to 20 (log power); full-scale model: one rest run. Dashed lines, straight-line fit in log-log coordinates over 0 to 100~Hz; shading, the theta (4 to 12~Hz), beta (13 to 25~Hz) and gamma (25 to 100~Hz) bands. \textbf{(B)} Power relative to the fitted background, mean over seeds; values above 1 are peaks above the background. \textbf{(C)} Frequency and height of the largest beta-band value in each run. Values in Supplementary Table~S11.}\label{fig:S3}
\end{figure}

\end{document}